\pdfoutput=1
\documentclass[manuscript,nonacm]{acmart}

\setcopyright{none}
\renewcommand\footnotetextcopyrightpermission[1]{}
\renewcommand\keywordsname{Keywords}

\makeatletter
\AtBeginDocument{%
\fancypagestyle{firstpagestyle}{%
  \fancyhf{}%
  \renewcommand{\headrulewidth}{\z@}%
  \renewcommand{\footrulewidth}{\z@}%
  \fancyfoot[L]{\footnotesize Corresponding author: Nicolas Nadisic, \href{mailto:nicolas.nadisic@ugent.be}{nicolas.nadisic@ugent.be}}%
}
\fancypagestyle{standardpagestyle}{%
  \fancyhf{}%
  \renewcommand{\headrulewidth}{\z@}%
  \renewcommand{\footrulewidth}{\z@}%
  \fancyhead[LE,RO]{\thepage}%
  \fancyhead[RE]{\@shortauthors}%
  \fancyhead[LO]{\shorttitle}%
  \fancyfoot[RO,LE]{\footnotesize Preprint}%
}%
\pagestyle{standardpagestyle}%
}
\makeatother
\authorsaddresses{}

\usepackage{graphicx} 
\usepackage{subcaption}
\usepackage{array}
\newcolumntype{L}[1]{>{\raggedright\arraybackslash}p{#1}} 
\usepackage{amsmath} 
\usepackage{url}
\usepackage{cleveref}
\usepackage{tikz}

\usepackage[ruled,vlined]{algorithm2e}
\let\oldnl\nl
\newcommand{\nonl}{\renewcommand{\nl}{\let\nl\oldnl}}
\crefname{algocf}{alg.}{algs.}
\Crefname{algocf}{Algorithm}{Algorithms}
\crefname{AlgoLine}{line}{lines}
\Crefname{AlgoLine}{Line}{Lines}

\usepackage{pgfplots}
\usepgfplotslibrary{groupplots}
\pgfplotsset{compat=1.18}
\usepackage{xcolor}
\definecolor{mypurple}{rgb}{0.5961,0.3059,0.6392}
\definecolor{mygreen}{rgb}{0.7020,0.8706,0.4118}
\definecolor{myorange}{rgb}{0.9843,0.5020,0.4471}
\definecolor{myblue}{rgb}{0.3373,0.7059,0.9137}
\tikzset{every plot/.style=thick}
\pgfplotsset{is legend/.append style={font=\footnotesize}}

\begin{document}

\title{Human-centric Content-based Image Retrieval for the Visual Arts}

\author{Nicolas Nadisic}
\email{nicolas.nadisic@ugent.be}
\affiliation{%
  \department{GAIM, Department of Telecommunications and Information Processing}
  \institution{Ghent University}
  \city{Ghent}
  \country{Belgium}}
\affiliation{%
  \institution{Royal Institute for Cultural Heritage (KIK-IRPA)}
  \city{Brussels}
  \country{Belgium}}

\author{Eva Coudyzer}
\email{eva.coudyzer@kikirpa.be}
\affiliation{%
  \institution{Royal Institute for Cultural Heritage (KIK-IRPA)}
  \city{Brussels}
  \country{Belgium}}

\author{Aleksandra Pizurica}
\email{aleksandra.pizurica@ugent.be}
\affiliation{%
  \department{GAIM, Department of Telecommunications and Information Processing}
  \institution{Ghent University}
  \city{Ghent}
  \country{Belgium}}

\begin{abstract}
  Content-based image retrieval (CBIR) offers a promising way to navigate the growing digital collections of art images, where textual metadata is often sparse and rarely describes visual content.
  Existing art-focused CBIR systems rely on convolutional networks fine-tuned for style classification: their embeddings become specialized to artistic style and transfer poorly to other criteria, and they return results without letting the user refine the search.
  We introduce a human-centric CBIR framework that addresses both limitations by keeping the user in control of what counts as similar.
  First, it uses a self-supervised vision transformer as a general-purpose feature extractor, without any task-specific fine-tuning.
  Second, it makes retrieval interactive: over successive rounds, the user marks results as relevant or irrelevant, and the system re-ranks the collection using a Rocchio-style score that combines positive and negative feedback.
  We evaluate the framework on the WikiArt dataset ($81{,}444$ paintings) under three retrieval criteria of different nature, namely artistic style, artist, and Christian iconography, and compare it against the state-of-the-art baseline.
  The fine-tuned baseline performs well only on style, its training task, whereas the self-supervised encoder transfers evenly across all three criteria.
  Relevance feedback improves retrieval further but its effect is bounded by the encoder.
  After a few rounds of simulated feedback, the general-purpose encoder reaches the precision of the specialized state-of-the-art baseline on that baseline's own task, and clearly surpasses it on the others.
\end{abstract}


\maketitle

\section{Introduction}%
\label{sec:intro}

The growing digitization of paintings and other artworks opens new opportunities for researchers in art history and the general public. However, online collections are sometimes hard to navigate due to their large sizes and relative lack of structure or searchable textual description or metadata.
Also, existing metadata, titles, or tags may not capture the full essence of a painting's visual characteristics, making it difficult for users to find similar artworks or explore visual themes.
Content-based image retrieval (CBIR) addresses this limitation by enabling users to search an image database through visual content itself.
It consists in finding images that are similar to a given input image, in terms of visual content, objects or actions depicted, patterns, color palette, or composition.
As such, CBIR has the potential to transform how users interact with digital art collections.
Historically, CBIR has been a challenging task in image processing, as it is difficult to even define formally the notion of visual similarity~\cite{dubey2021decade}.

\begin{figure}[ht]
  \centering
  \includegraphics[width=\textwidth]{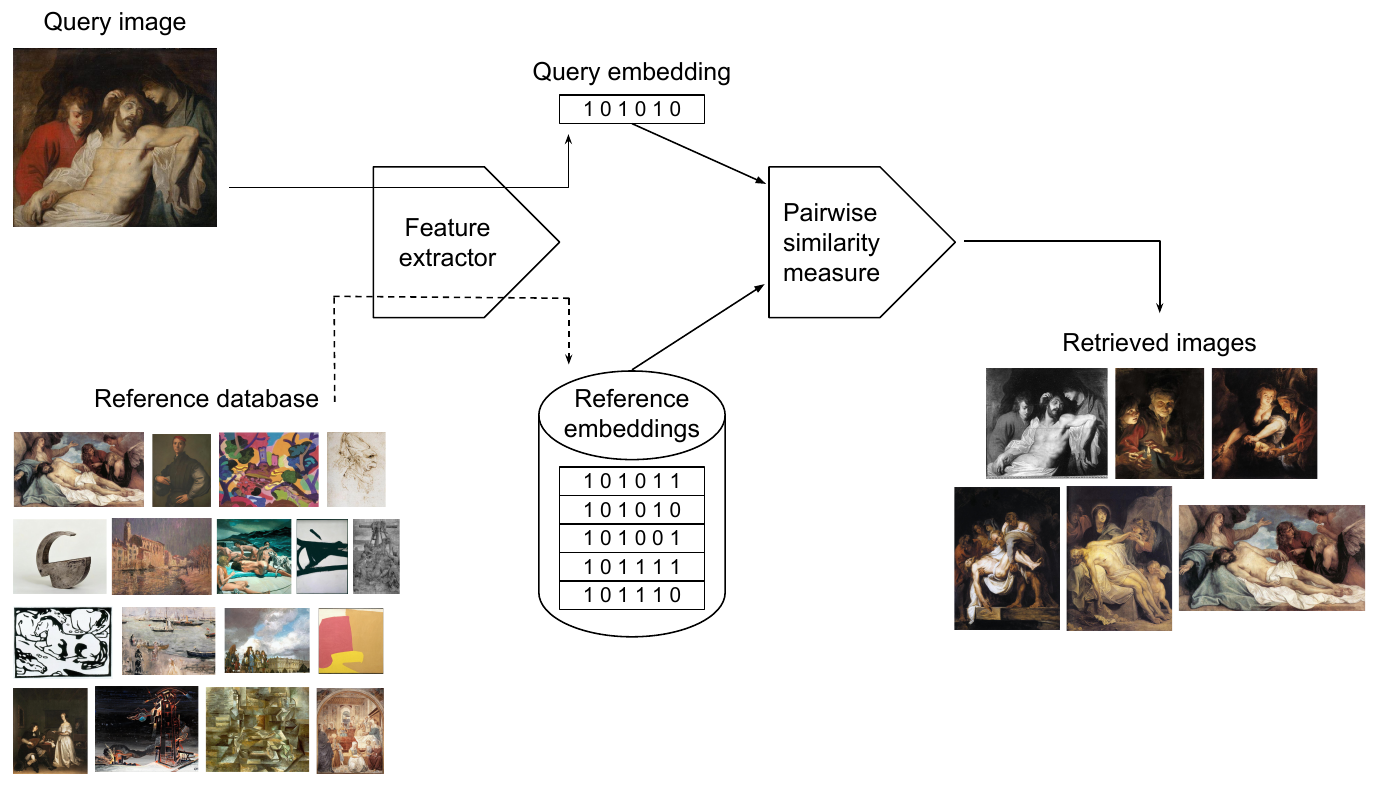}
  \caption{\label{fig:figcbir}Illustration of a content-based image retrieval framework.}
  \Description{A diagram of a content-based image retrieval pipeline. A query image, a painting of the dead Christ, passes through a feature extractor that turns it into a query embedding, shown as a short binary code. The images of a reference database of varied artworks pass through the same extractor and are stored as reference embeddings. A pairwise similarity measure compares the query embedding with the reference embeddings and outputs the retrieved images, which are religious scenes similar to the query.}
\end{figure}

A central challenge in CBIR is the \emph{semantic gap}, that is the discrepancy between the digital representation of an image (a grid of pixels, each described by a set of intensity values, three in the case of RGB) and the high-level semantic concepts that humans use to interpret and compare images, such as style, composition, colors, or depicted objects and actions.
A key task in CBIR is therefore to design a \emph{feature extractor} that maps images to points in a latent feature space where geometric proximity reflects semantic similarity, thus enabling efficient retrieval via distance metrics such as $\ell_2$ or cosine similarity.
We illustrate a CBIR framework in \Cref{fig:figcbir}.

Early attempts to bridge this gap rely on hand-crafted feature sets.
Local gradient-based descriptors such as SIFT~\cite{lowe_object_1999} and SURF~\cite{bay_surf_2006} capture features invariant to scale and rotation, while global descriptors based on color histograms, texture filters, or shape contours~\cite{yueContentbased2011,zhaoContent2016} summarize the overall appearance of an image.
Although computationally lightweight and interpretable, these representations struggle to capture the kind of higher-level visual concepts that are most relevant to human users.

To overcome this limitation, modern CBIR systems rely on \emph{learned embeddings}, that are high-level feature sets computed by (deep) neural networks~\cite{babenkoNeural2014}.
Such networks are trained on a relevant task, such as image classification or self-supervised feature learning, and the activations from one of the intermediate or final layers are taken as the image embedding.
Those deep-learning-based methods showed unprecedented performance at CBIR~\cite{dubey2021decade}, but they rely on large labeled datasets to be trained effectively.
In the field of art investigation, such datasets are scarce as labeling is a time-consuming process requiring human experts.
Standard CBIR systems are trained on generic datasets such as ImageNet~\cite{dengImageNet2009}, containing images scraped from the web.
They tend to perform poorly on artworks, as the visual features most relevant in art such as aesthetic features, color palettes, textures, or compositions, are not necessarily learned on generic image datasets.
Therefore, several authors proposed CBIR systems specialized for images of artworks, see for example~\cite{castellanoRetrieving2021,castellanoDeep2022,masclefDeep2024}.
Those works are based on convolutional neural networks that are pre-trained on ImageNet, and then fine-tuned on a smaller dataset of painting images such as WikiArt~\cite{saleh2015wikiart}.

Those art-focused methods present several limitations.
First, they are all based on classification-trained networks.
The embeddings used are computed using a deep neural network trained for object classification on ImageNet and then fine-tuned to classify painting images according to a single criterion, such as style (i.e.\ art movement) or genre.
The resulting embeddings are thus over-specialized to their training criterion and less adapted to other high-level semantic features such as iconography or composition.
Second, and most importantly, they output results in a ``take it or leave it'' fashion, and do not allow the user to refine the search by giving feedback on the relevance of the results.
Both limitations reflect a system-centric design: the model imposes its own fixed criterion of similarity, and the user has no means to correct or redefine it.

\begin{figure}[ht]
  \centering
  \begin{subfigure}{0.24\textwidth}
    \centering
    \includegraphics[width=\textwidth]{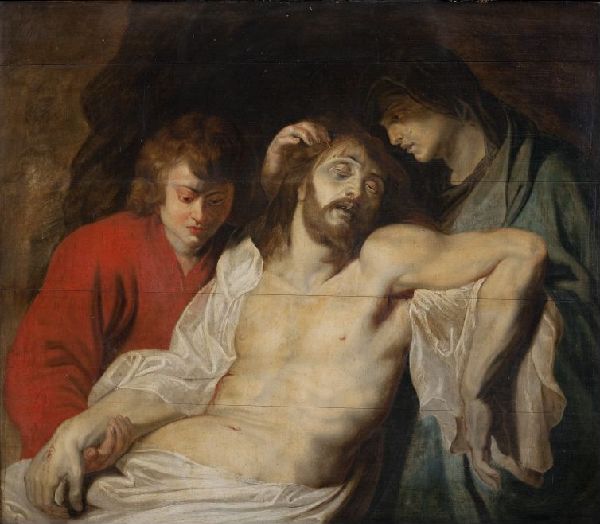}
    \caption{}
  \end{subfigure}\hfill
  \begin{subfigure}{0.24\textwidth}
    \centering
    \includegraphics[width=\textwidth]{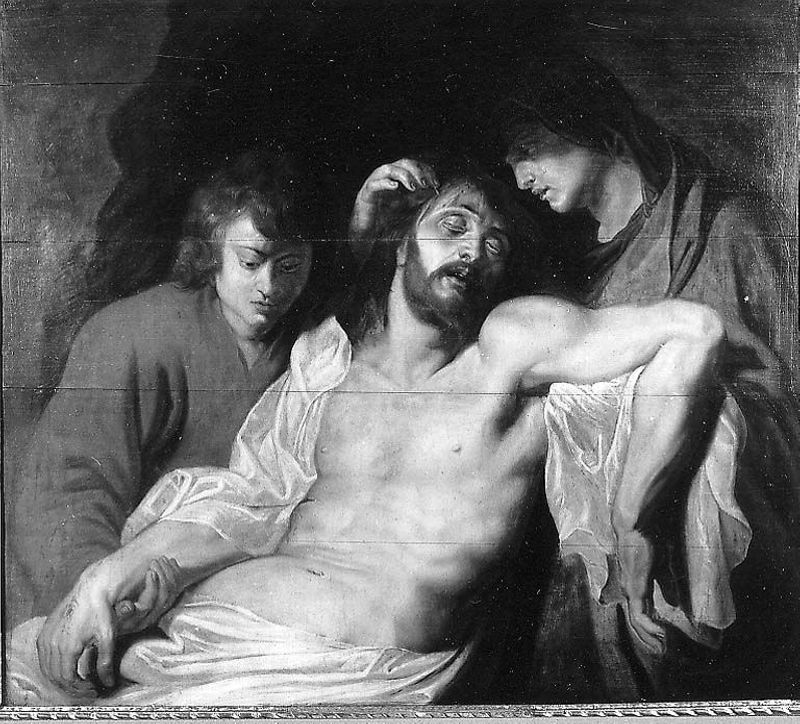}
    \caption{}
  \end{subfigure}\hfill
  \begin{subfigure}{0.2\textwidth}
    \centering
    \includegraphics[width=\textwidth]{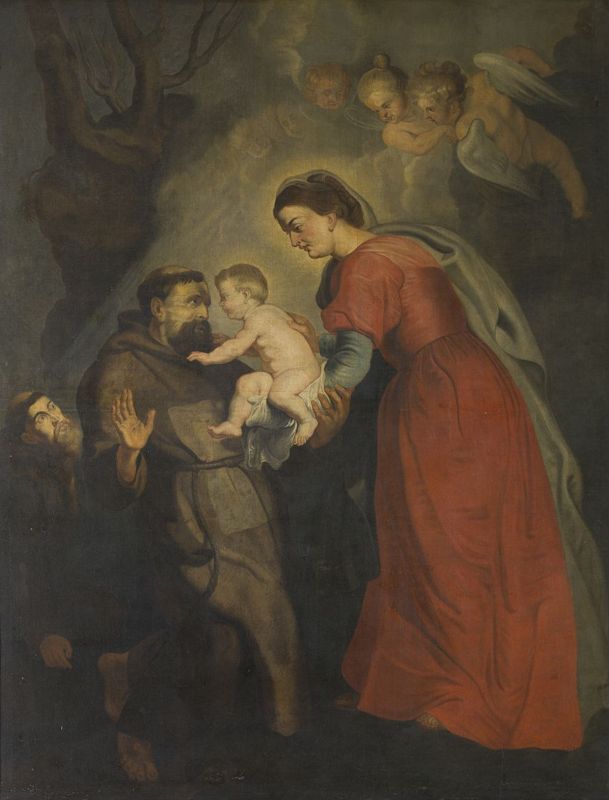}
    \caption{}
  \end{subfigure}\hfill
  \begin{subfigure}{0.24\textwidth}
    \centering
    \includegraphics[width=\textwidth]{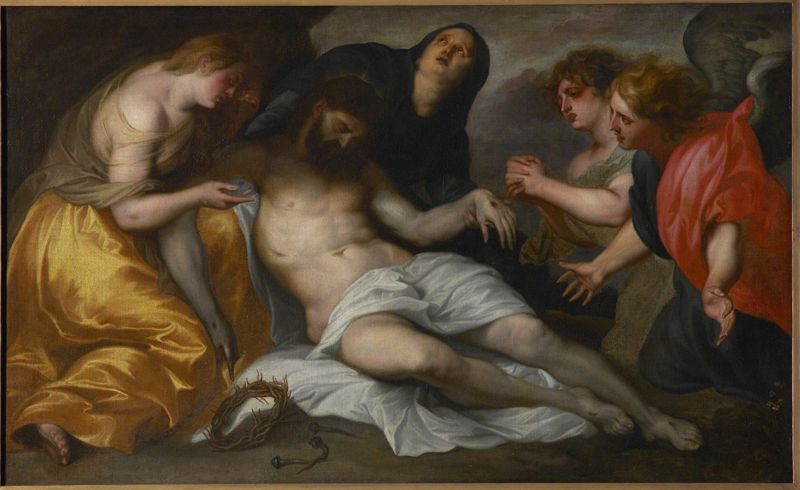}
    \caption{}
  \end{subfigure}
  \caption{\label{fig:similarity}Image (a) is a painting by Rubens representing a lamentation of Christ. Which is most similar, a grayscale photo of the same painting (b), a different painting by the same artist (c), or a painting of the same lamentation scene by a different artist, Van Dyck (d)?
  \protect\anon[Image credits are withheld to preserve anonymity during review.]{Images from KIK-IRPA, Brussels (Belgium). From left to right, cliché numbers x040206, m136315, x045343, z009309.}}
  \Description{Four images side by side. (a) A colour painting by Rubens of the lamentation of Christ, with the pale body of Christ in the centre. (b) A grayscale photograph of the same painting. (c) Another painting by Rubens, The Virgin Handing the Christ Child to Saint Francis of Assisi. (d) A lamentation of Christ painted by Van Dyck, with a similar composition but a different style.}
\end{figure}

Relevance feedback is an interactive paradigm in which the user evaluates the returned results and indicates which are relevant to their query.
It is well established in standard CBIR~\cite{zhou2003relevance}.
The system then updates its ranking accordingly, repeating the process over several rounds.
This mechanism is particularly valuable in the art domain for several reasons.
Visual similarity in art is even more subjective and multidimensional than usual, see \cref{fig:similarity} for an illustration.
A user may seek paintings that share a color palette, a compositional structure, a specific iconography, or a characteristic brushwork; criteria that are difficult to convey through a single example image and that vary across users and search goals.
Moreover, art historians and lay users often approach collections in an exploratory, open-ended fashion, refining their understanding of what they are looking for as they browse.
Relevance feedback is ideally suited to this mode: by accumulating positive and negative examples over successive rounds, it allows the CBIR system to converge toward the user's intent without requiring the user to define it explicitly upfront.

In this article, we introduce a novel retrieval framework for art images.
The feature extractor is based on a vision transformer trained using self-supervised learning, which produces embeddings that better capture high-level visual semantics.
The framework is designed in a human-centric fashion, allowing the user to provide relevance feedback (positive and negative) to refine the search and orient it in the desired direction.
By human-centric, we mean that the system does not impose a single fixed notion of visual similarity but instead adapts to the individual user's evolving and subjective sense of relevance, keeping the user in control of the search.
This article is organized as follows.
In \Cref{sec:rel} we describe the state of the art in CBIR, including methods specialized in art images.
\Cref{sec:contrib} presents our main contribution, that is a human-centric CBIR framework for art images.
In \Cref{sec:xp} we evaluate our proposed method on the WikiArt dataset: we first illustrate its behavior on two interactive retrieval sessions, then compare it quantitatively against existing methods on three retrieval tasks, namely style, artist, and iconography.
\Cref{sec:conclu} concludes this article.

\section{Related work}%
\label{sec:rel}

CBIR for the visual arts has received growing attention, and we refer the reader to~\cite{castellanoDeep2021,castellanoBrief2021} for surveys of deep learning methods applied to the extraction and recognition of patterns in paintings and drawings.

Early CBIR systems for artworks rely on hand-crafted descriptors that summarize low-level visual properties.
For instance, the authors of~\cite{zhaoContent2016} combine color, texture, and shape features for painting retrieval, and a similar approach tailored to mobile devices is developed in~\cite{companioni-britoMobileBased2018}.
While interpretable and computationally cheap, such descriptors capture only low-level appearance and struggle with the higher-level semantics most relevant to art.

More recent CBIR systems use embeddings produced by deep neural networks.
For example, several deep learning architectures are compared for painter classification in~\cite{kelekPainter2019}.
The existing work most relevant to our study is~\cite{masclefDeep2024}.
It uses a ResNet50 as feature extractor, pretrained for image classification on ImageNet and fine-tuned on WikiArt style classification, and retrieves images via approximate nearest neighbor search with an angular distance.
ResNet50~\cite{heDeep2016} is a $50$-layer residual convolutional network, and ImageNet~\cite{dengImageNet2009} is a dataset of about $1.2$ million natural images labeled over $1{,}000$ object categories, on which such networks are commonly pretrained for classification.
As detailed in the next sections, our work improves on~\cite{masclefDeep2024}, especially on criteria other than style, by using a more generic self-supervised model for feature extraction, and by adding a relevance feedback mechanism.
Other works cluster artworks based on embeddings learned by a DenseNet121~\cite{castellanoDeep2022}, or extract features with a VGG16, apply PCA, and use the $\ell_2$ distance to find nearest neighbors and build a graph revealing links between artworks and artists~\cite{castellanoVisual2021}.
Although they do not tackle CBIR directly, the latter are closely related to~\cite{masclefDeep2024} as the computation of embeddings is identical, the only difference being their use of the embeddings and pairwise similarity to perform clustering instead of CBIR.
A few recent works~\cite{tyagi2026enhanced} combine hand-crafted descriptors with learned embeddings, but the performance improvement is only marginal compared to purely learned embeddings.
A common trait of these methods is that they rely on networks trained for classification, a limitation that we discussed in \Cref{sec:intro}.

More recently, a learning-to-rank stage was proposed to refine retrieval results~\cite{yemelianenkoLearning2023}: candidates retrieved with ResNet50 embeddings and approximate nearest neighbor search are re-ranked by a LambdaMART model trained on re-ranked lists, so that the results reflect a criterion chosen by an art expert.
Like ours, this work acknowledges that relevance depends on the user's criterion.
However, the criterion is learned offline from re-ranked lists, whereas our method adapts the ranking online from the user's positive and negative examples, on top of a general-purpose self-supervised encoder.

Another line of work enriches retrieval with information beyond the visual content itself.
Semantic relations between artists and artworks such as location, genre, and media are incorporated in~\cite{efthymiouGraph2021}, while contextual metadata such as author, school, and period is exploited in~\cite{garciaContextAware2019}.
Along the same lines, a recommender system fusing textual and visual features is proposed in~\cite{yilmaElements2023}, and textual information is likewise leveraged in~\cite{baldratiExploiting2022}.
Finally, two works make retrieval interactive by asking the user for text-based feedback~\cite{guoDialogbased2018,baldratiComposed2023}.
While this research direction is promising, it is outside the scope of our work, which focuses on visual content similarity.

Most of these existing works assume that the user is looking for ``a class of similar items'', and therefore they treat CBIR as a kind of image classification task, with a rigid and somehow arbitratry definition of similarity.
In practice, however, the user interaction with the image collection can be exploratory and open-ended.
Our method adopts this relative view by combining positive and negative relevance feedback to refine the search.
This is the core of our human-centric approach, where relevance is defined by the individual user rather than by a predefined class.

\section{Our contribution: a human-centric algorithm for content-based image retrieval}%
\label{sec:contrib}

\begin{figure}[ht]
  \centering
  \includegraphics[width=\textwidth]{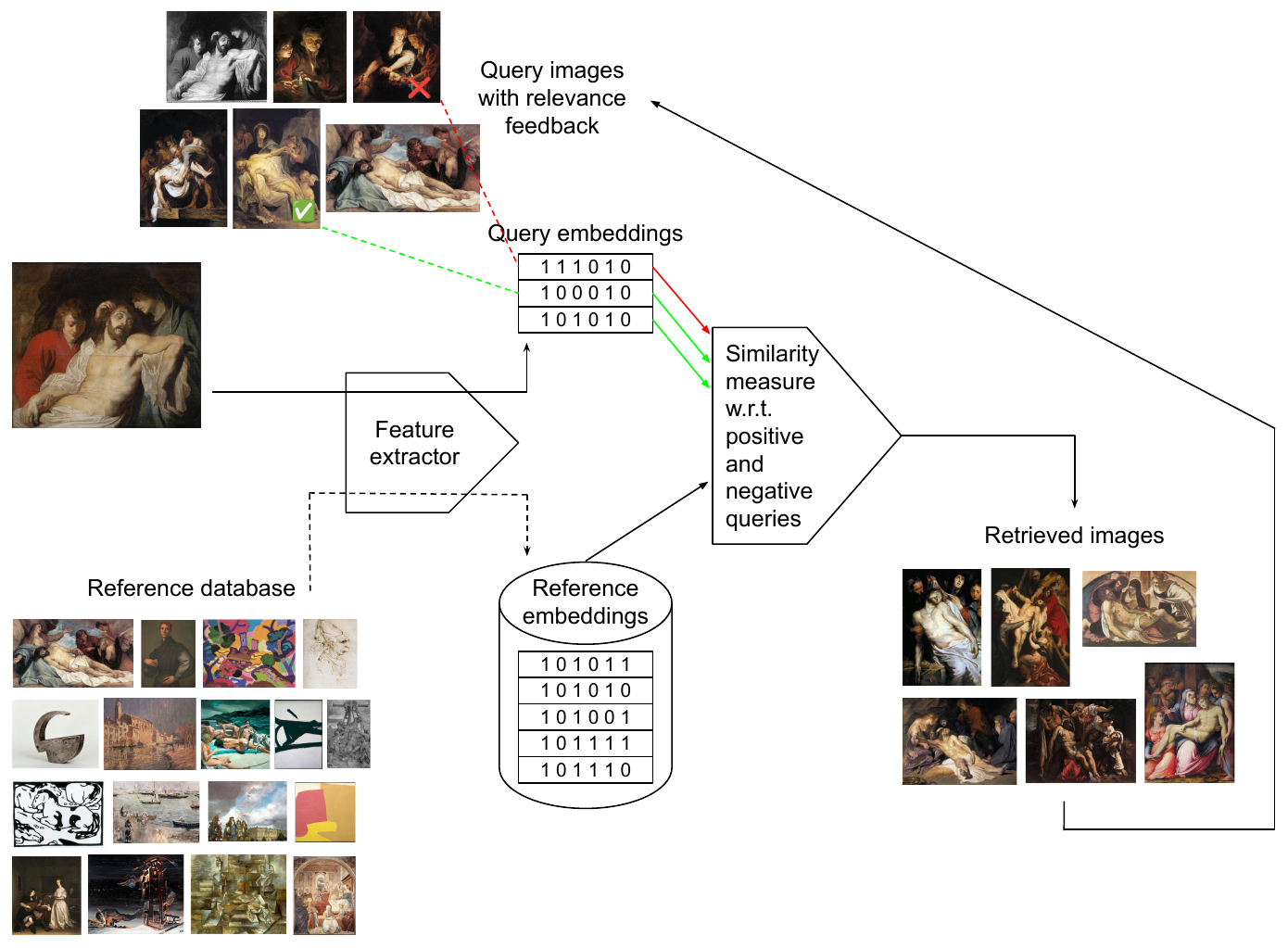}
  \caption{\label{fig:interactivecbir}Illustration of our interactive, human-centric CBIR framework, showing how the user's positive and negative feedback steers retrieval over successive rounds.}
  \Description{The same retrieval pipeline as the previous diagram, extended with a feedback loop. The retrieved images are sent back to the user, who marks some as relevant (green check mark) and others as irrelevant (red cross). These images join the original query as positive and negative queries. All query embeddings are fed to a similarity measure that rewards closeness to the positive queries and penalizes closeness to the negative ones. The collection is re-ranked accordingly, and the loop repeats over several rounds.}
\end{figure}

Our contribution is a human-centric CBIR framework for art images, illustrated in \Cref{fig:interactivecbir}.
It rests on two design choices that set it apart from existing methods.
First, we use a self-supervised vision transformer as feature extractor, which produces general-purpose embeddings that are not specialized for any single retrieval criterion.
Second, we make retrieval interactive: over successive rounds, the user marks returned images as relevant or irrelevant, and the framework refines its ranking accordingly using both positive and negative feedback.
Both choices serve the same human-centric goal: the encoder avoids committing to any single notion of similarity, leaving that choice to the user, while the feedback loop lets the user express and refine it.
We detail these two components below.

\textbf{Feature extraction.}
We extract image embeddings with DINOv2~\cite{oquab2023dinov2}, a vision transformer trained by self-supervision.
This choice departs from the convolutional encoders used in prior art-focused CBIR systems, which are pretrained for image classification on ImageNet and then fine-tuned for a single classification criterion, such as style or genre, on WikiArt.
Because DINOv2 is trained without labels and without any classification objective, its embeddings are not biased toward a particular notion of similarity such as artistic style; they transfer more evenly across criteria such as artist or iconography, as we show empirically in \Cref{sec:xp}.
DINOv2 is released in four sizes, ViT-S/14, ViT-B/14, ViT-L/14, and ViT-g/14, whose embedding dimensions are $384$, $768$, $1024$, and $1536$, respectively.
We use the intermediate ViT-B/14 model, so that each image $x$ is mapped to an embedding $\mathbf{e}(x) \in \mathbb{R}^{768}$.
This choice offers a good trade-off between embedding quality and computational cost.

\textbf{Similarity score.}
To measure the pairwise similarity between two embeddings, we use the standard cosine similarity defined as
\begin{equation}
\label{eq:sim}
\cos(\mathbf{e}_1, \mathbf{e}_2)
= \frac{\mathbf{e}_1^\top \mathbf{e}_2}
{\lVert \mathbf{e}_1 \rVert_2 \, \lVert \mathbf{e}_2 \rVert_2} .
\end{equation}
Its value lies in the range $[-1, 1]$, where $1$ (resp. $-1$) indicates maximum (resp. minimum) similarity.

Rather than comparing a candidate against a single query, our framework compares it against a set of positive examples $\mathcal{Q}^+$ and a set of negative examples $\mathcal{Q}^-$.
Following the relevance-feedback formulation of Rocchio~\cite{rocchio1971relevance}, we score each candidate image $x$ by the difference between its mean cosine similarity to the positive examples and its mean cosine similarity to the negative ones:
\begin{equation}
\label{eq:score}
  s(x, \mathcal{Q}^+, \mathcal{Q}^-)
  =
  \frac{1}{|\mathcal{Q}^+|}
  \sum_{y \in \mathcal{Q}^+}
  \cos(\mathbf{e}(x), \mathbf{e}(y))
  -
  \frac{1}{|\mathcal{Q}^-|}
  \sum_{y \in \mathcal{Q}^-}
  \cos(\mathbf{e}(x), \mathbf{e}(y)) .
\end{equation}
When the negative set is empty, we set the second term to zero, so the score reduces to the mean similarity to the positive set.
A high score thus indicates an image that resembles the examples the user marked as relevant while differing from those marked as irrelevant.

\textbf{Our method.}
Our proposed method is described in \Cref{alg:ouralgo}.
Given an initial query, we compute the pairwise similarity between the query image and each of the reference images $x \in \mathcal{R}$ (\cref{line:computesim}).
We then rank the images by order of similarity and present the top-$W$ images to the user, who indicates a set of relevant ones $\mathcal{P}$ (added to $\mathcal{Q}^{+}$) and a set of irrelevant ones $\mathcal{N}$ (added to $\mathcal{Q}^{-}$).
We again compute a similarity score $s(x)$ for each image $x \in \mathcal{R}$, this time in relation to the sets of all positive and negative examples $\mathcal{Q}^{+}$ and $\mathcal{Q}^{-}$.
The algorithm stops when the user stops giving feedback, that is when $\mathcal{P} = \mathcal{N} = \emptyset$.
Note that, in practice, the encodings $\mathbf{e}(x)$ for all $x \in \mathcal{R}$ are computed once and for all before running the algorithm, thus incurring no computational cost during the interactive retrieval process.

\begin{algorithm}[h]
  \LinesNumbered
  \SetAlgoSkip{small}
  \SetAlgoInsideSkip{small}
  \caption{Human-centric CBIR\label{alg:ouralgo}}
  \DontPrintSemicolon

  \KwIn{
    Reference image collection $\mathcal{R}$;
    initial query image $q_0$;
    pretrained visual encoder $\mathbf{e}(\cdot)$;
    number of returned images $W$
  }
  \KwOut{
    Ranked list of images matching the refined user query
  }

  \BlankLine
  Initialize positive query set $\mathcal{Q}^+ \leftarrow \{q_0\}$\;
  Initialize negative query set $\mathcal{Q}^- \leftarrow \emptyset$\;

  \BlankLine
  \While{user provides feedback}{

    \ForEach{reference image $x \in \mathcal{R}$}{\label{line:computesim}
      Compute positive similarity:
      \[
        s^+(x) = \frac{1}{|\mathcal{Q}^+|}
        \sum_{y \in \mathcal{Q}^+}
        \cos(\mathbf{e}(x), \mathbf{e}(y))
      \]
      Compute negative similarity:
      \[
        s^-(x) = \frac{1}{|\mathcal{Q}^-|}
        \sum_{y \in \mathcal{Q}^-}
        \cos(\mathbf{e}(x), \mathbf{e}(y))
      \]
      Compute final score $s(x) = s^+(x) - s^-(x)$\;
    }

    Rank all images in $\mathcal{R}$ by decreasing $s(x)$\;
    Present the top-$W$ ranked images to the user\;
    User selects a set of positive examples $\mathcal{P}$\;
    User selects a set of negative examples $\mathcal{N}$\;

    \ForEach{$x \in \mathcal{P}$}{
      Add $x$ to $\mathcal{Q}^+$ and remove $x$ from $\mathcal{R}$\;
    }

    \ForEach{$x \in \mathcal{N}$}{
      Add $x$ to $\mathcal{Q}^-$ and remove $x$ from $\mathcal{R}$\;
    }
  }

  \BlankLine
  \Return final top-$W$ ranked images and refined positive query set $\mathcal{Q}^+$\;
\end{algorithm}

\section{Experiments}%
\label{sec:xp}

In this section, we evaluate our proposed method on a dataset of paintings, first qualitatively on two interactive sessions, then quantitatively.
To facilitate reproducibility, we make our code and test scripts publicly available under a free software license\footnote{\anon[Open source Git repository omitted for blind review, will be included upon acceptance.]{\url{https://gitlab.com/nnadisic/cbir-art}}}.

\subsection{Dataset and retrieval tasks}%
\label{subsec:tasks}

We conduct our experiments on the WikiArt dataset~\cite{saleh2015wikiart}, a large publicly available collection of $81{,}444$ fine-art images organized by style, that is, by artistic movement.
Existing works cited above evaluate their proposals on a style classification task, that is they test whether the algorithm is able to retrieve images in the same style as the query image.
We argue that this protocol alone does not truly assess retrieval capacity along the dimensions most relevant to art historians, whose search goals are diverse and rarely reducible to style alone.
However, it is still useful to evaluate quantitatively a CBIR framework.
Therefore, we evaluate retrieval under this criterion and two other ground-truth criteria, defining three complementary experiments, summarized in \Cref{tab:taxonomies}:
\begin{itemize}
  \item Style: A result is relevant if it shares the query's artistic movement. WikiArt provides $27$ style labels (e.g.\ Baroque, Impressionism, Ukiyo-e), used directly as ground truth. Every image of WikiArt (that is, $81{,}444$ images) acts as both a query and a candidate.
  \item Artist: A result is relevant if it is by the same artist as the query. We retain the $976$ artists with at least $10$ paintings, leading to $79{,}486$ labeled images.
  \item Iconography: A result is relevant if it depicts the same Christian iconographic scene as the query (e.g.\ Annunciation, Nativity, Crucifixion).
        We focus on Christian iconography because its scenes follow visually codified conventions of composition, figures, and attributes, yet recur across several centuries, regions, and styles, making it a well-defined criterion partly independent of style and artist.
        We retain the $11$ scenes with at least $10$ paintings, leading to $1{,}491$ labeled images.
        See \Cref{app:labels} for the full construction and per-category counts.
\end{itemize}
For the style task, all images are used as queries.
For the artist and iconography tasks, only labeled images are used as queries, while the entire collection forms the search pool; unlabeled images thus act as distractors, yielding a realistic open-set evaluation.
The three criteria represent different levels of semantic abstraction: low-level stylistic appearance, artist-specific style, and high-level iconographic content.

\begin{table}[ht]
  \centering
  \caption{The three evaluation tasks on WikiArt, all derived from filenames or subfolder names.}
  \label{tab:taxonomies}
  \begin{tabular}{lrrr}
    \hline
    Task & \#\,classes & \#\,labeled images & Search pool \\
    \hline
    Style & $27$ & $81{,}444$ & $81{,}444$ \\
    Artist & $976$ & $79{,}486$ & $81{,}444$ \\
    Iconography & $11$ & $1{,}491$ & $81{,}444$ \\
    \hline
  \end{tabular}
\end{table}

\subsection{Compared methods}%
\label{subsec:methods}

Our comparison crosses two feature extractors with three feedback modes, for six configurations in total.
The two feature extractors are:
\begin{itemize}
  \item ResNet50, a specialized baseline reproducing the state-of-the-art method for art CBIR of Masclef et al.~\cite{masclefDeep2024}. They fine-tune an ImageNet-pretrained ResNet50 for style classification on WikiArt, so style, which is also one of our three evaluation criteria, is the baseline's genuine home task. We faithfully reimplemented their method from the article's description, keeping the same architecture and training procedure; see \Cref{app:resnet50} and our code repository for details.
  \item DINOv2, a self-supervised encoder used off-the-shelf, without any task-specific fine-tuning.
\end{itemize}
For each extractor we evaluate three feedback modes:
\begin{itemize}
  \item \emph{baseline}: retrieval by embedding similarity to the query, without relevance feedback.
  \item \emph{RF+}: relevance feedback with positive examples only.
  \item \emph{RF+-}: relevance feedback with both positive and negative examples.
\end{itemize}
Applying relevance feedback to ResNet50, and not only to DINOv2, lets us separate the contribution of the feedback mechanism from that of the feature extractor.

\subsection{Evaluation protocol}%
\label{subsec:protocol}

We report precision at $k$ (P@$k$) and recall at $k$ (R@$k$) for $k \in \{1, 5, 10, 20, 50\}$.
For a query image $q$ with label $\ell(q)$, the relevant set $\mathcal{S}(q) = \{x \in \mathcal{R} : \ell(x) = \ell(q),\, x \neq q\}$ gathers all other images of the collection $\mathcal{R}$ sharing that label, and $\mathcal{T}_k(q)$ denotes the $k$ top-ranked results returned for $q$. We then define
\begin{equation}
  \text{P@}k(q) = \frac{|\mathcal{T}_k(q) \cap \mathcal{S}(q)|}{k},
  \qquad
  \text{R@}k(q) = \frac{|\mathcal{T}_k(q) \cap \mathcal{S}(q)|}{|\mathcal{S}(q)|}.
\end{equation}
In plain terms, P@$k$ is the fraction of the top $k$ retrieved images that are actually relevant, i.e.\ how many of the $k$ images shown to the user match the query's criterion; R@$k$ is the fraction of all relevant images in the collection that the system managed to place among the top $k$.
Both are averaged first over the queries of each label and then over labels, so that every class contributes equally regardless of size.
Because each label covers only hundreds to a few thousand images within the $81{,}444$-image pool, the number of relevant items far exceeds $k$, so R@$k$ is bounded well below $1$ by construction and is meaningful only in relative comparison between methods.

Relevance feedback is simulated with an oracle that uses the ground-truth labels: at each round, the top-$W$ results of the current ranking are inspected, relevant ones are added to $\mathcal{Q}^+$ and (for RF+-) irrelevant ones to $\mathcal{Q}^-$, and the collection is re-ranked.
Feedback accumulates across rounds.
At every round the whole collection, except the query itself, is re-ranked, including the images already used as feedback, and all metrics are computed on the final ranking after the last round.
Images that the oracle has already confirmed as relevant therefore remain in the ranking and count towards P@$k$ and R@$k$, as they would in the final result list shown to a real user.
This provides an upper bound on the gain achievable from a user giving perfect feedback after reviewing $W$ results per round.
Unless stated otherwise, we use a feedback window $W = 10$ and $10$ rounds.

\subsection{Qualitative illustration: two retrieval sessions}%
\label{subsec:demo}

\begin{figure}[p]
  \centering
  \begin{subfigure}{\textwidth}
    \centering
    \includegraphics[width=0.16\textwidth]{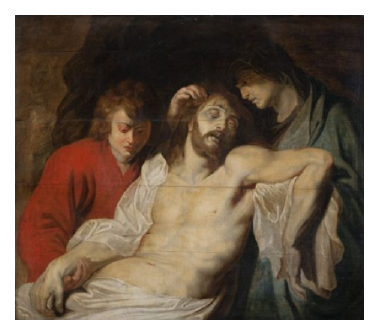}
    \caption{Query: a lamentation of Christ by Rubens, not part of WikiArt.}
    \label{fig:session0}
  \end{subfigure}
  \par\medskip
  \begin{subfigure}{\textwidth}
    \centering
    \includegraphics[width=0.7\textwidth]{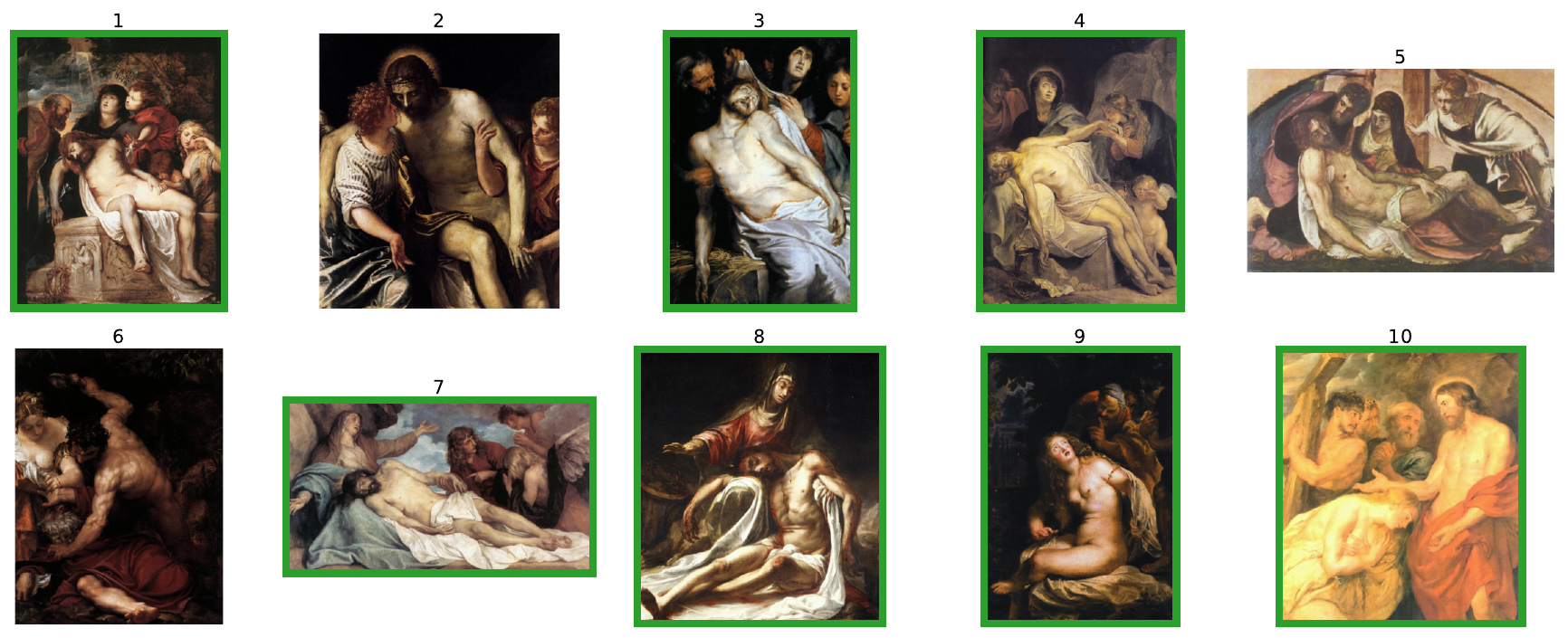}
    \caption{Round 1, query alone: seven Baroque paintings.}
    \label{fig:sessionbaroque1}
  \end{subfigure}
  \par\medskip
  \begin{subfigure}{\textwidth}
    \centering
    \includegraphics[width=0.7\textwidth]{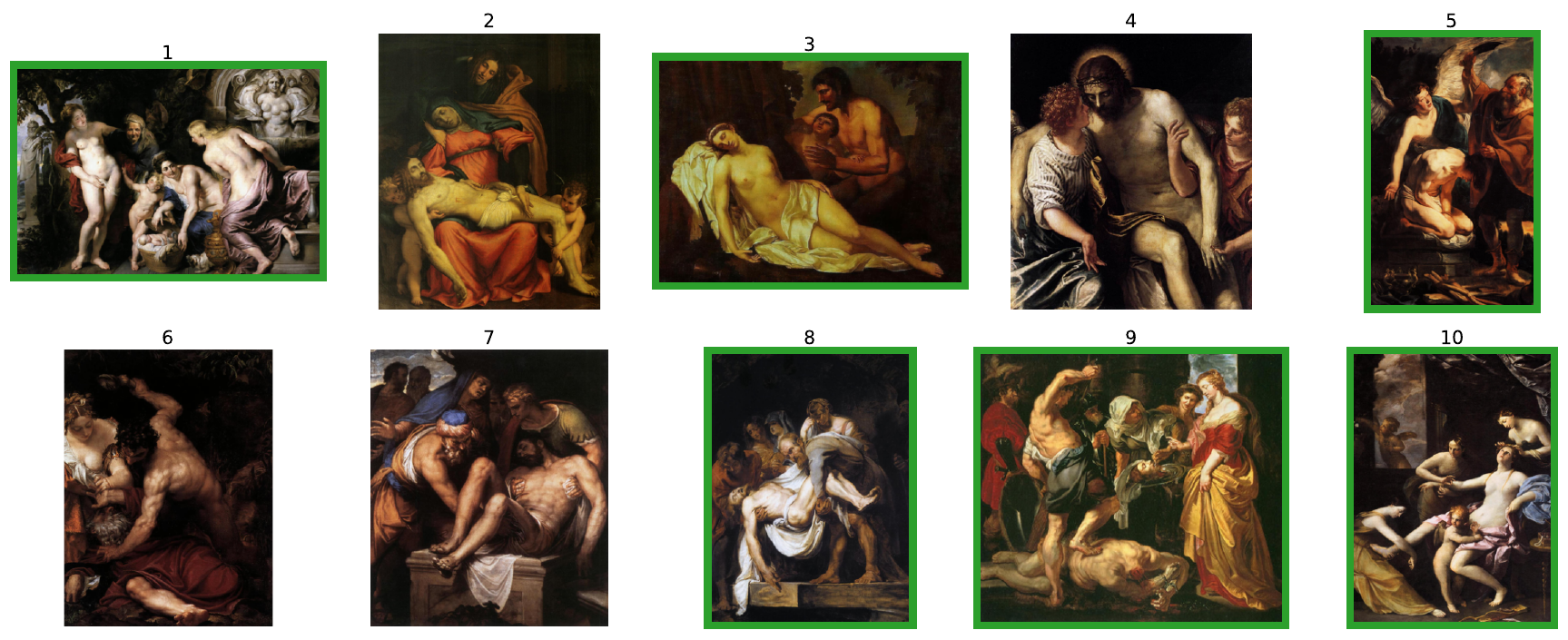}
    \caption{Round 2: six new Baroque paintings, of varied subjects.}
    \label{fig:sessionbaroque2}
  \end{subfigure}
  \par\medskip
  \begin{subfigure}{\textwidth}
    \centering
    \includegraphics[width=0.7\textwidth]{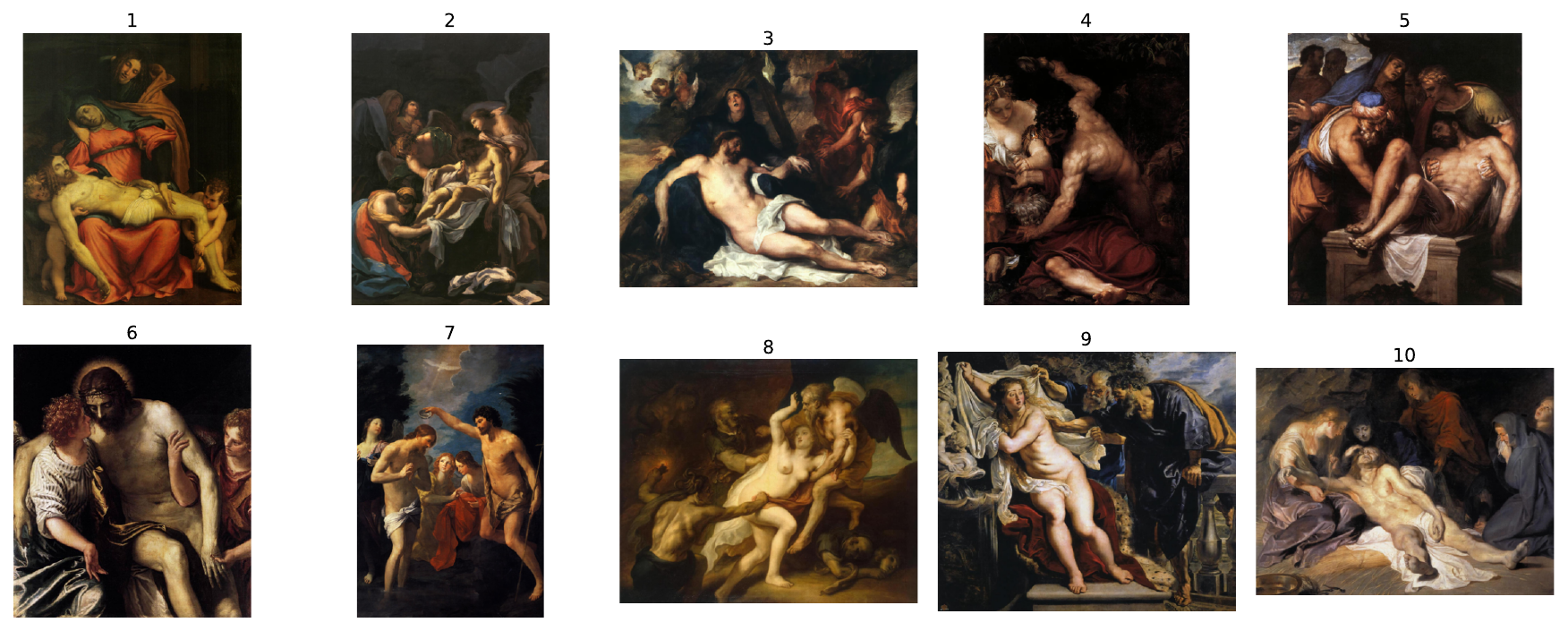}
    \caption{Round 3, final result: five new Baroque paintings, and Renaissance paintings with a similar composition and color palette.}
    \label{fig:sessionbaroque3}
  \end{subfigure}
  \caption{\label{fig:session-baroque}Interactive search on WikiArt for Baroque paintings, with $W = 10$. Green frames indicate positive feedback (Baroque); unframed images received no feedback. The user stops giving feedback after round 2.}
  \Description{A query painting followed by three rows of ten numbered result images, one row per round. Green frames mark the Baroque paintings the user judged relevant; unframed images received no feedback. Round 1 contains seven Baroque paintings, all framed green. Round 2 brings six new Baroque paintings with varied subjects. The final round, without feedback, shows dark religious scenes with a pale central body: Baroque paintings and Renaissance works with a similar composition and palette.}
\end{figure}

Before the quantitative results, we illustrate how our framework behaves in real interactive sessions.
In both sessions below, the user starts from the same query: the Rubens lamentation of \Cref{fig:similarity} (a), a Baroque painting which is not part of WikiArt (\Cref{fig:session0}).
The first round, based on the query alone, already returns mostly Baroque and Mannerist religious scenes, four of which are lamentations: the encoder captures both the style and the subject of the query.
The two sessions differ only in what the user is looking for, and thus in the feedback they give.

In the first session, shown in \Cref{fig:session-baroque}, the user is looking for style similarity, that is Baroque paintings.
Baroque paintings are marked as relevant according to the WikiArt style labels, and the other paintings, all Renaissance works (early, high, northern, and mannerist), are left unmarked, so the session uses positive feedback only.
The first round contains seven Baroque paintings out of ten (\Cref{fig:sessionbaroque1}), all marked as relevant.
The second round contains six new Baroque paintings, of varied subjects (\Cref{fig:sessionbaroque2}).
After the user stops giving feedback, the final ranking contains five new Baroque paintings, and the remaining five are close to them: four Mannerist and High Renaissance religious scenes by Veronese and Lotto, and an early burial of Christ by Goya (\Cref{fig:sessionbaroque3}).
All the returned paintings share a similar composition and palette: a pale nude body at the center stands out against a dark background, in the \emph{chiaroscuro} characteristic of Baroque painting.
The feedback thus orients the search toward the style of the query rather than its subject.

\begin{figure}[p]
  \centering
  \begin{subfigure}{\textwidth}
    \centering
    \includegraphics[width=0.16\textwidth]{img/session/query.pdf}
    \caption{Query: a lamentation of Christ by Rubens, not part of WikiArt (same as \Cref{fig:session0}).}
    \label{fig:sessionlament0}
  \end{subfigure}
  \par\medskip
  \begin{subfigure}{\textwidth}
    \centering
    \includegraphics[width=0.7\textwidth]{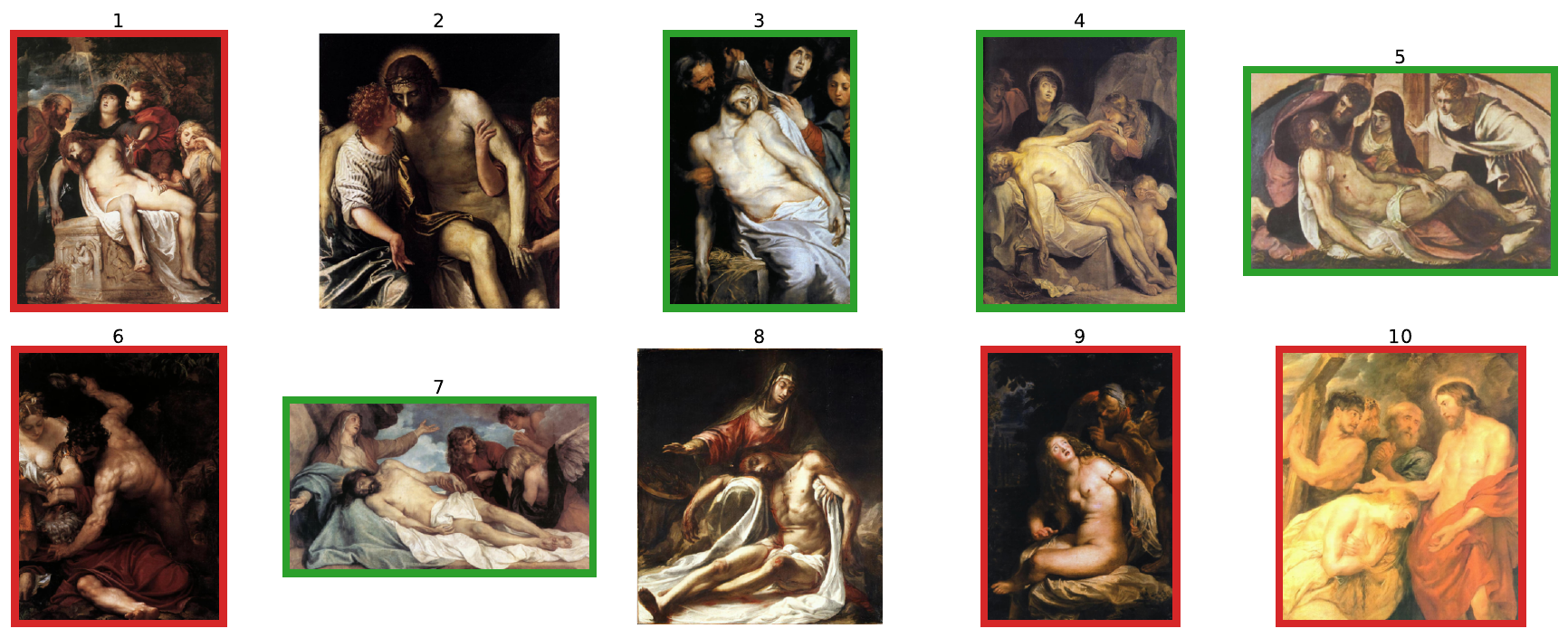}
    \caption{Round 1, query alone (same as \Cref{fig:sessionbaroque1}): mostly Baroque and Mannerist religious scenes, including four lamentations.}
    \label{fig:session1}
  \end{subfigure}
  \par\medskip
  \begin{subfigure}{\textwidth}
    \centering
    \includegraphics[width=0.7\textwidth]{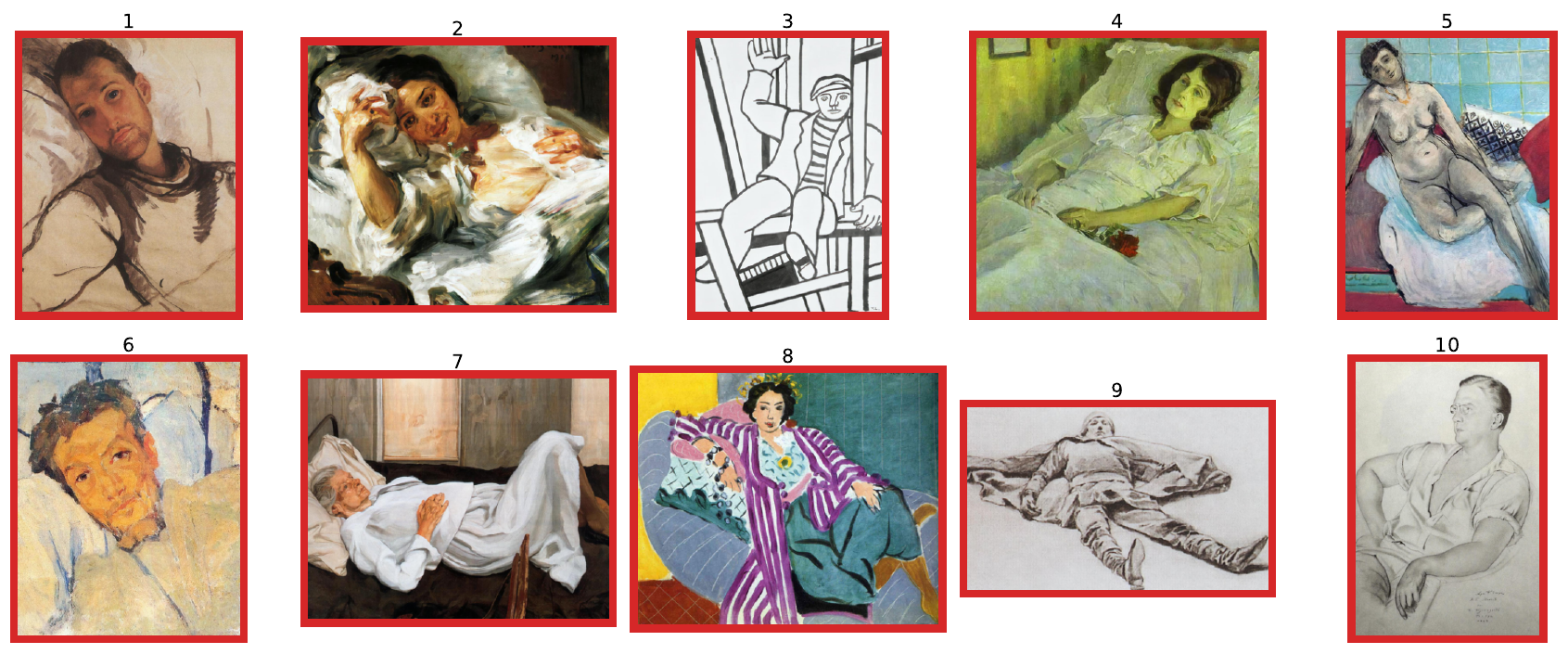}
    \caption{Round 2: after the first negative examples, the results drift to modern portraits and nudes.}
    \label{fig:session2}
  \end{subfigure}
  \caption{\label{fig:session-a}Interactive search on WikiArt for lamentations of Christ, with $W = 10$. Green and red frames indicate respectively positive feedback (lamentations) and negative feedback (unrelated scenes); no frame means no feedback. Scenes that are not lamentations but are visually similar such as pietàs, depositions, and entombments are left unmarked. Continued in \Cref{fig:session-b}.}
  \Description{A query painting followed by two rows of ten numbered result images. In round 1, mostly Baroque and Mannerist religious scenes are returned; the four lamentations of Christ are framed green (relevant) and the unrelated scenes red (irrelevant). In round 2, the results drift away to modern portraits and nudes, all framed red: the negative feedback dominates and pushes the ranking away from what was rejected.}
\end{figure}

\begin{figure}[p]
  \centering
  \begin{subfigure}{\textwidth}
    \centering
    \includegraphics[width=0.7\textwidth]{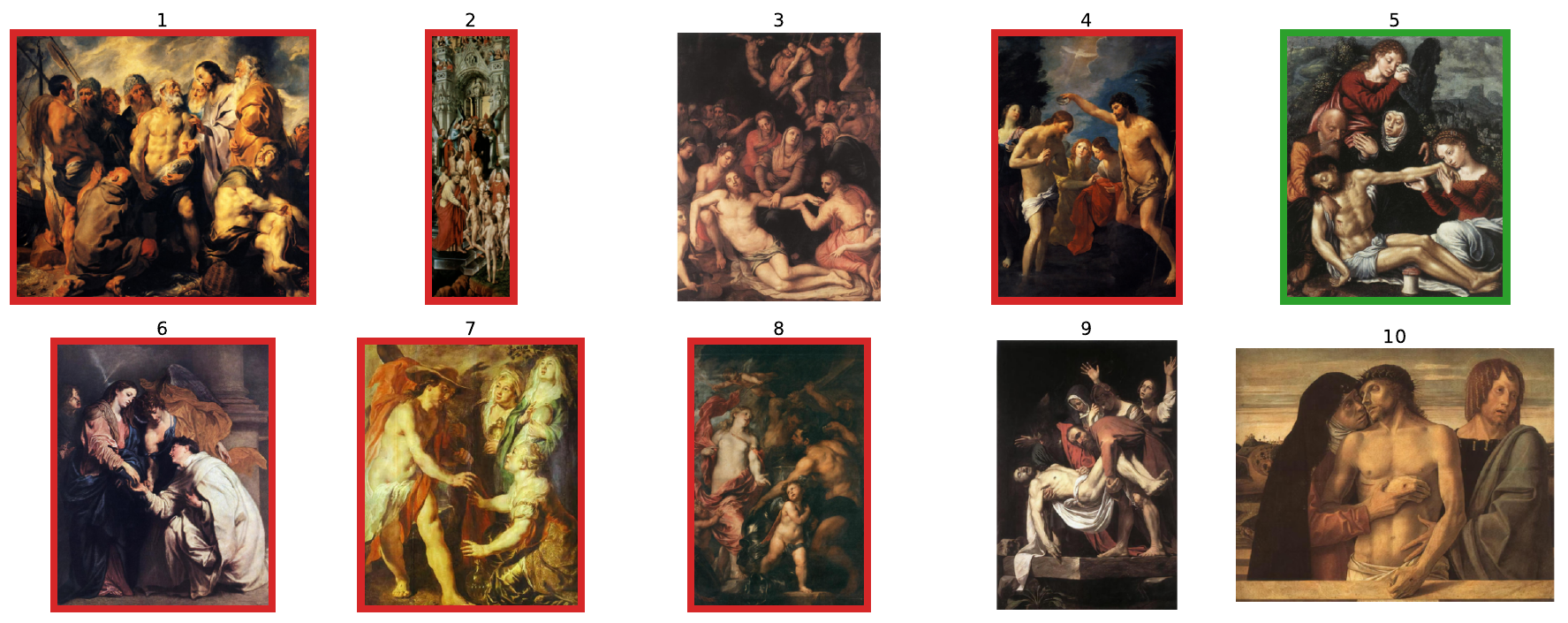}
    \caption{Round 3: back to religious painting, with a first new lamentation (5).}
    \label{fig:session3}
  \end{subfigure}
  \par\medskip
  \begin{subfigure}{\textwidth}
    \centering
    \includegraphics[width=0.7\textwidth]{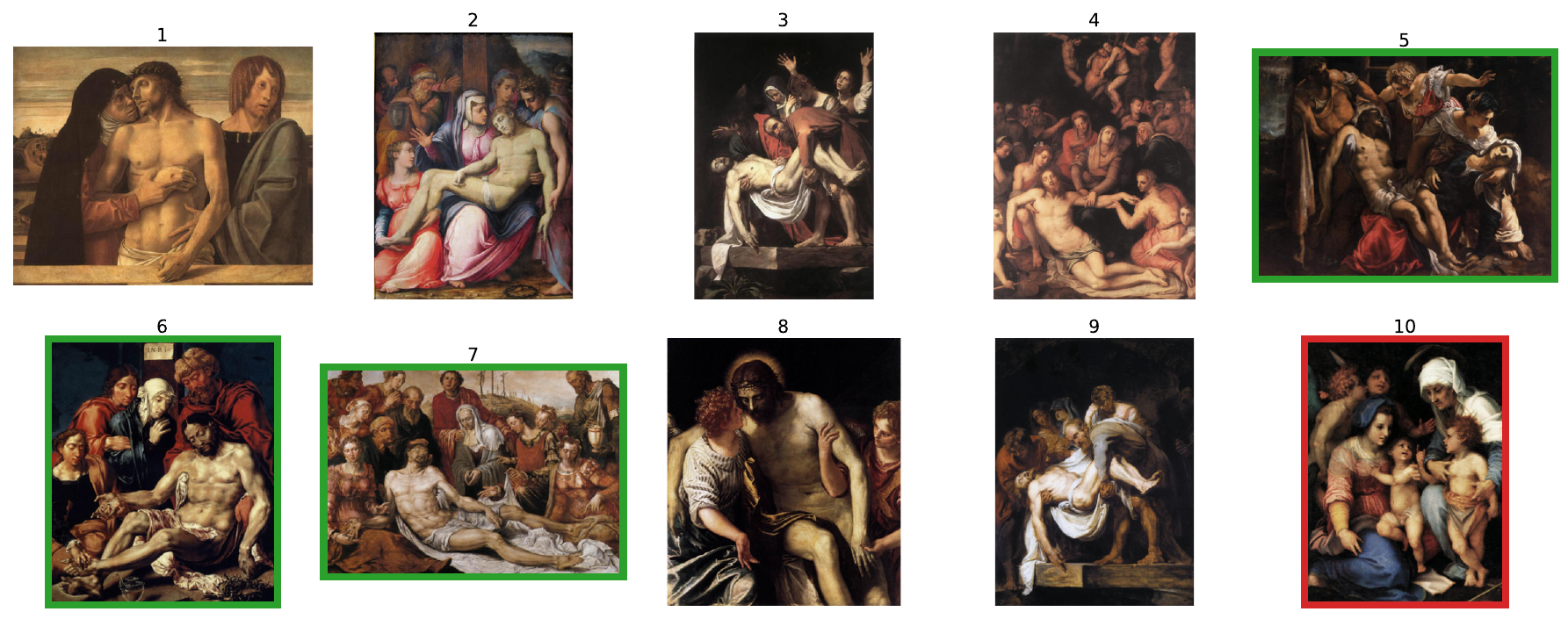}
    \caption{Round 4: the results now gather around the dead Christ, with three new lamentations (5--7).}
    \label{fig:session4}
  \end{subfigure}
  \par\medskip
  \begin{subfigure}{\textwidth}
    \centering
    \includegraphics[width=0.7\textwidth]{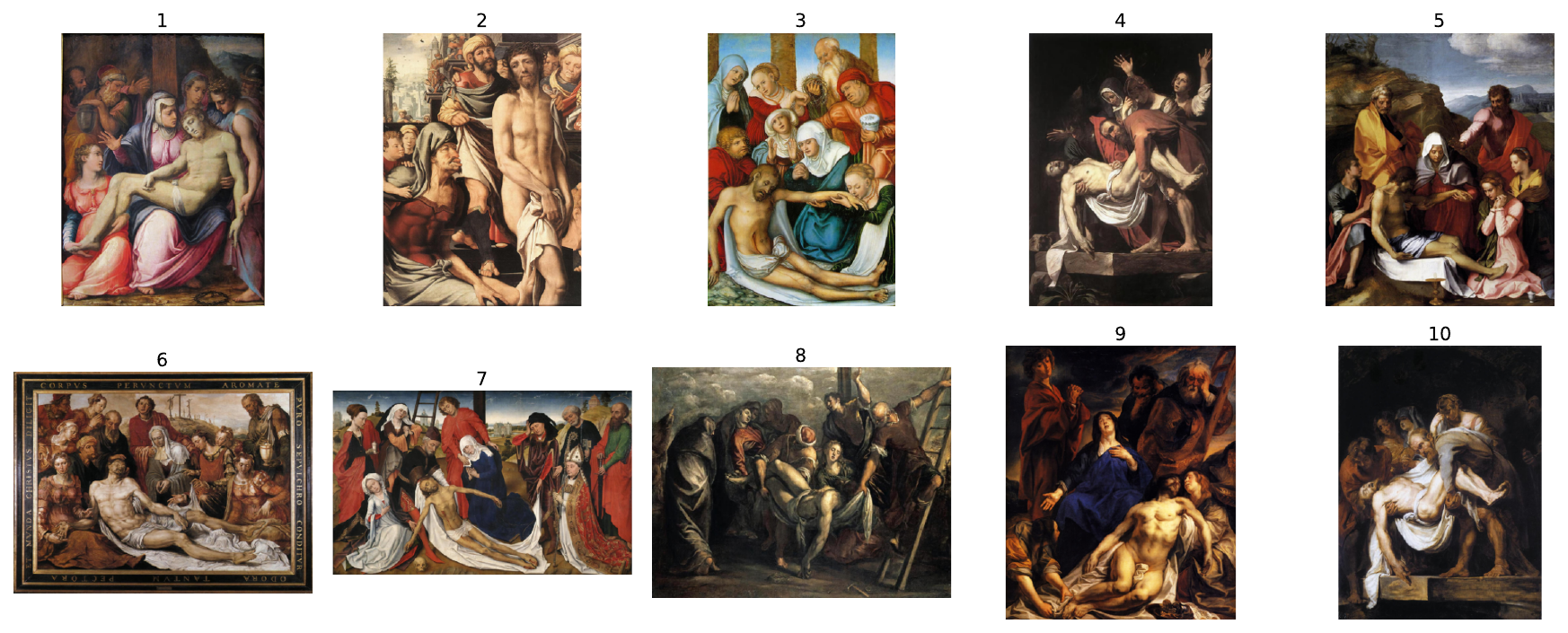}
    \caption{Round 5, final result: nine of the ten images depict the dead Christ (lamentations, depositions, entombments, and a pietà).}
    \label{fig:session5}
  \end{subfigure}
  \caption{\label{fig:session-b}Continuation of the interactive search of \Cref{fig:session-a}. The user stops giving feedback after round 4.}
  \Description{Three rows of ten numbered result images continuing the session. In round 3, the results return to religious painting, with one new lamentation framed green. In round 4, they gather around the dead Christ, with three new lamentations. In the final round 5, without further feedback, nine of the ten images depict the dead Christ: lamentations, depositions, entombments, and a pietà.}
\end{figure}

In the second session, shown in \Cref{fig:session-a,fig:session-b}, the user is looking for lamentations of Christ.
The first round is the same as in the previous session (\Cref{fig:session1}); the user now marks the four lamentations as relevant, and the unrelated scenes as irrelevant.
In the second round, the ranking drifts to modern portraits and nudes (\Cref{fig:session2}), which the user all marks as irrelevant.
This is a characteristic behavior of positive-and-negative feedback, which we quantify in \Cref{subsec:results}: with few positive examples, the negative term of the score~\eqref{eq:score} dominates and pushes the ranking away from what was rejected rather than toward what was accepted.
From the third round on, the accumulated feedback brings the results back to religious painting (\Cref{fig:session3}), then gathers them around the dead Christ (\Cref{fig:session4}).
After the user stops giving feedback, the final ranking contains nine images of the dead Christ out of ten (\Cref{fig:session5}).
Note that the related scenes, such as pietàs, depositions, and entombments, were never marked: the user did not need to define these neighboring categories explicitly, as they emerge from the visual similarity to the positive examples representing lamentations.
Starting from the same query as the first session, the feedback thus orients the search toward the subject of the query rather than its style.

\subsection{Quantitative results and discussion}%
\label{subsec:results}

\Cref{fig:style_k_v,fig:artist_k_v,fig:iconography_k_v} report precision and recall as a function of the rank cutoff $k$, and \Cref{fig:style_rounds_v,fig:artist_rounds_v,fig:iconography_rounds_v} report their evolution over feedback rounds.
Note that, given that each class contains only hundreds or a few thousand images within the $81{,}444$-image pool, the absolute value of recall is always small.
Therefore, we do not discuss its absolute value but rather its relative value between the different methods compared.

\newcommand{\resultslegend}{%
    \hspace*{14mm}%
    \begin{tikzpicture}
        \begin{axis}[
            hide axis, scale only axis, width=1pt, height=1pt,
            xmin=0, xmax=1, ymin=0, ymax=1,
            legend columns=3,
            legend cell align={left},
            legend style={at={(0.5,0.5)}, anchor=center, draw=gray!50,
                font=\footnotesize,
                /tikz/every even column/.append style={column sep=1em}},
        ]
        \addlegendimage{color=myblue, mark=square*, solid}\addlegendentry{DINOv2}
        \addlegendimage{color=mygreen, mark=triangle*, solid}\addlegendentry{DINOv2 RF+}
        \addlegendimage{color=myorange, mark=diamond*, solid}\addlegendentry{DINOv2 RF+-}
        \addlegendimage{color=myblue, mark=square, dashed}\addlegendentry{ResNet50}
        \addlegendimage{color=mygreen, mark=triangle, dashed}\addlegendentry{ResNet50 RF+}
        \addlegendimage{color=myorange, mark=diamond, dashed}\addlegendentry{ResNet50 RF+-}
        \end{axis}
    \end{tikzpicture}%
}

\begin{figure}[p]
    \centering
    \resultslegend\par\medskip
    \begin{subfigure}{0.49\textwidth}
        \centering
        \begin{tikzpicture}
            \begin{groupplot}[
                group style={group size=1 by 2, vertical sep=3em, x descriptions at=edge bottom},
                width=\textwidth,
                ymin=0,
                scaled y ticks=false,
                yticklabel style={/pgf/number format/fixed, /pgf/number format/precision=2},
                xtick={1,5,10,20,50}, xticklabels={1,5,10,20,50},
                xlabel={$k$},
                grid=both,
                grid style={line width=0.3pt, draw=gray!30},
            ]
            \nextgroupplot[title={P@$k$}, ylabel={Precision}]
            \addplot[color=myblue, mark=square*, solid] table[x=k, y=DINOv2_Baseline_P] {dat/style_k.dat};
            \addplot[color=mygreen, mark=triangle*, solid] table[x=k, y=DINOv2_RFpos_P] {dat/style_k.dat};
            \addplot[color=myorange, mark=diamond*, solid] table[x=k, y=DINOv2_RFposneg_P] {dat/style_k.dat};
            \addplot[color=myblue, mark=square, dashed] table[x=k, y=ResNet_Baseline_P] {dat/style_k.dat};
            \addplot[color=mygreen, mark=triangle, dashed] table[x=k, y=ResNet_RFpos_P] {dat/style_k.dat};
            \addplot[color=myorange, mark=diamond, dashed] table[x=k, y=ResNet_RFposneg_P] {dat/style_k.dat};

            \nextgroupplot[title={R@$k$}, ylabel={Recall}]
            \addplot[color=myblue, mark=square*, solid] table[x=k, y=DINOv2_Baseline_R] {dat/style_k.dat};
            \addplot[color=mygreen, mark=triangle*, solid] table[x=k, y=DINOv2_RFpos_R] {dat/style_k.dat};
            \addplot[color=myorange, mark=diamond*, solid] table[x=k, y=DINOv2_RFposneg_R] {dat/style_k.dat};
            \addplot[color=myblue, mark=square, dashed] table[x=k, y=ResNet_Baseline_R] {dat/style_k.dat};
            \addplot[color=mygreen, mark=triangle, dashed] table[x=k, y=ResNet_RFpos_R] {dat/style_k.dat};
            \addplot[color=myorange, mark=diamond, dashed] table[x=k, y=ResNet_RFposneg_R] {dat/style_k.dat};
            \end{groupplot}
        \end{tikzpicture}
        \caption{As a function of the rank cutoff $k$.}
        \label{fig:style_k_v}
    \end{subfigure}
    \hfill
    \begin{subfigure}{0.49\textwidth}
        \centering
        \begin{tikzpicture}
            \begin{groupplot}[
                group style={group size=1 by 2, vertical sep=3em, x descriptions at=edge bottom},
                width=\textwidth,
                ymin=0,
                scaled y ticks=false,
                yticklabel style={/pgf/number format/fixed, /pgf/number format/precision=2},
                xmin=0, xmax=10, xtick={0,1,2,3,4,5,6,7,8,9,10}, xticklabels={0,1,2,3,4,5,6,7,8,9,10},
                xlabel={Rounds},
                grid=both,
                grid style={line width=0.3pt, draw=gray!30},
            ]
            \nextgroupplot[title={P@$10$}, ylabel={Precision}]
            \addplot[color=myblue, mark=square*, mark indices={1}, solid] table[x=R, y=DINOv2_Baseline_P] {dat/style_rounds.dat};
            \addplot[color=mygreen, mark=triangle*, solid] table[x=R, y=DINOv2_RFpos_P] {dat/style_rounds.dat};
            \addplot[color=myorange, mark=diamond*, solid] table[x=R, y=DINOv2_RFposneg_P] {dat/style_rounds.dat};
            \addplot[color=myblue, mark=square, mark indices={1}, dashed] table[x=R, y=ResNet_Baseline_P] {dat/style_rounds.dat};
            \addplot[color=mygreen, mark=triangle, dashed] table[x=R, y=ResNet_RFpos_P] {dat/style_rounds.dat};
            \addplot[color=myorange, mark=diamond, dashed] table[x=R, y=ResNet_RFposneg_P] {dat/style_rounds.dat};

            \nextgroupplot[title={R@$10$}, ylabel={Recall}, yticklabel style={/pgf/number format/fixed, /pgf/number format/precision=3}]
            \addplot[color=myblue, mark=square*, mark indices={1}, solid] table[x=R, y=DINOv2_Baseline_R] {dat/style_rounds.dat};
            \addplot[color=mygreen, mark=triangle*, solid] table[x=R, y=DINOv2_RFpos_R] {dat/style_rounds.dat};
            \addplot[color=myorange, mark=diamond*, solid] table[x=R, y=DINOv2_RFposneg_R] {dat/style_rounds.dat};
            \addplot[color=myblue, mark=square, mark indices={1}, dashed] table[x=R, y=ResNet_Baseline_R] {dat/style_rounds.dat};
            \addplot[color=mygreen, mark=triangle, dashed] table[x=R, y=ResNet_RFpos_R] {dat/style_rounds.dat};
            \addplot[color=myorange, mark=diamond, dashed] table[x=R, y=ResNet_RFposneg_R] {dat/style_rounds.dat};
            \end{groupplot}
        \end{tikzpicture}
        \caption{Over feedback rounds, at $k = 10$.}
        \label{fig:style_rounds_v}
    \end{subfigure}
    \caption{\label{fig:style_v}Retrieval on WikiArt (Style) for the DINOv2 and ResNet50 backbones, each with its baseline and relevance-feedback variants (RF+, RF+-) at $W=10$, $R=10$ rounds. Solid lines: DINOv2; dashed: ResNet50. The legend applies to all panels.}
    \Description{Line charts of precision (top) and recall (bottom) for six methods: DINOv2 and ResNet50, each without feedback, with positive feedback (RF+), and with positive and negative feedback (RF+-). Left panels vary the rank cutoff k from 1 to 50; right panels show 10 feedback rounds at k = 10. The ResNet50 baseline, fine-tuned for style, is nearly flat at a precision of about 0.79, well above the DINOv2 baseline (0.42 at k = 10). Feedback raises both encoders, and with RF+- both reach about 0.95 at k = 1. Over rounds, RF+- first drops below the baselines in round 1, then overtakes them after two to three rounds and keeps improving.}
\end{figure}

\begin{figure}[p]
    \centering
    \resultslegend\par\medskip
    \begin{subfigure}{0.49\textwidth}
        \centering
        \begin{tikzpicture}
            \begin{groupplot}[
                group style={group size=1 by 2, vertical sep=3em, x descriptions at=edge bottom},
                width=\textwidth,
                ymin=0,
                scaled y ticks=false,
                yticklabel style={/pgf/number format/fixed, /pgf/number format/precision=2},
                xtick={1,5,10,20,50}, xticklabels={1,5,10,20,50},
                xlabel={$k$},
                grid=both,
                grid style={line width=0.3pt, draw=gray!30},
            ]
            \nextgroupplot[title={P@$k$}, ylabel={Precision}]
            \addplot[color=myblue, mark=square*, solid] table[x=k, y=DINOv2_Baseline_P] {dat/artist_k.dat};
            \addplot[color=mygreen, mark=triangle*, solid] table[x=k, y=DINOv2_RFpos_P] {dat/artist_k.dat};
            \addplot[color=myorange, mark=diamond*, solid] table[x=k, y=DINOv2_RFposneg_P] {dat/artist_k.dat};
            \addplot[color=myblue, mark=square, dashed] table[x=k, y=ResNet_Baseline_P] {dat/artist_k.dat};
            \addplot[color=mygreen, mark=triangle, dashed] table[x=k, y=ResNet_RFpos_P] {dat/artist_k.dat};
            \addplot[color=myorange, mark=diamond, dashed] table[x=k, y=ResNet_RFposneg_P] {dat/artist_k.dat};

            \nextgroupplot[title={R@$k$}, ylabel={Recall}]
            \addplot[color=myblue, mark=square*, solid] table[x=k, y=DINOv2_Baseline_R] {dat/artist_k.dat};
            \addplot[color=mygreen, mark=triangle*, solid] table[x=k, y=DINOv2_RFpos_R] {dat/artist_k.dat};
            \addplot[color=myorange, mark=diamond*, solid] table[x=k, y=DINOv2_RFposneg_R] {dat/artist_k.dat};
            \addplot[color=myblue, mark=square, dashed] table[x=k, y=ResNet_Baseline_R] {dat/artist_k.dat};
            \addplot[color=mygreen, mark=triangle, dashed] table[x=k, y=ResNet_RFpos_R] {dat/artist_k.dat};
            \addplot[color=myorange, mark=diamond, dashed] table[x=k, y=ResNet_RFposneg_R] {dat/artist_k.dat};
            \end{groupplot}
        \end{tikzpicture}
        \caption{As a function of the rank cutoff $k$.}
        \label{fig:artist_k_v}
    \end{subfigure}
    \hfill
    \begin{subfigure}{0.49\textwidth}
        \centering
        \begin{tikzpicture}
            \begin{groupplot}[
                group style={group size=1 by 2, vertical sep=3em, x descriptions at=edge bottom},
                width=\textwidth,
                ymin=0,
                scaled y ticks=false,
                yticklabel style={/pgf/number format/fixed, /pgf/number format/precision=2},
                xmin=0, xmax=10, xtick={0,1,2,3,4,5,6,7,8,9,10}, xticklabels={0,1,2,3,4,5,6,7,8,9,10},
                xlabel={Rounds},
                grid=both,
                grid style={line width=0.3pt, draw=gray!30},
            ]
            \nextgroupplot[title={P@$10$}, ylabel={Precision}]
            \addplot[color=myblue, mark=square*, mark indices={1}, solid] table[x=R, y=DINOv2_Baseline_P] {dat/artist_rounds.dat};
            \addplot[color=mygreen, mark=triangle*, solid] table[x=R, y=DINOv2_RFpos_P] {dat/artist_rounds.dat};
            \addplot[color=myorange, mark=diamond*, solid] table[x=R, y=DINOv2_RFposneg_P] {dat/artist_rounds.dat};
            \addplot[color=myblue, mark=square, mark indices={1}, dashed] table[x=R, y=ResNet_Baseline_P] {dat/artist_rounds.dat};
            \addplot[color=mygreen, mark=triangle, dashed] table[x=R, y=ResNet_RFpos_P] {dat/artist_rounds.dat};
            \addplot[color=myorange, mark=diamond, dashed] table[x=R, y=ResNet_RFposneg_P] {dat/artist_rounds.dat};

            \nextgroupplot[title={R@$10$}, ylabel={Recall}]
            \addplot[color=myblue, mark=square*, mark indices={1}, solid] table[x=R, y=DINOv2_Baseline_R] {dat/artist_rounds.dat};
            \addplot[color=mygreen, mark=triangle*, solid] table[x=R, y=DINOv2_RFpos_R] {dat/artist_rounds.dat};
            \addplot[color=myorange, mark=diamond*, solid] table[x=R, y=DINOv2_RFposneg_R] {dat/artist_rounds.dat};
            \addplot[color=myblue, mark=square, mark indices={1}, dashed] table[x=R, y=ResNet_Baseline_R] {dat/artist_rounds.dat};
            \addplot[color=mygreen, mark=triangle, dashed] table[x=R, y=ResNet_RFpos_R] {dat/artist_rounds.dat};
            \addplot[color=myorange, mark=diamond, dashed] table[x=R, y=ResNet_RFposneg_R] {dat/artist_rounds.dat};
            \end{groupplot}
        \end{tikzpicture}
        \caption{Over feedback rounds, at $k = 10$.}
        \label{fig:artist_rounds_v}
    \end{subfigure}
    \caption{\label{fig:artist_v}Retrieval on WikiArt (Artist) for the DINOv2 and ResNet50 backbones, each with its baseline and relevance-feedback variants (RF+, RF+-) at $W=10$, $R=10$ rounds. Solid lines: DINOv2; dashed: ResNet50. The legend applies to all panels.}
    \Description{Same layout as the style figure, for artist retrieval. All ResNet50 curves stay low: precision at k = 10 is 0.07 without feedback and 0.12 with RF+-, below the DINOv2 baseline without feedback (0.16). DINOv2 with RF+- is the best configuration by a large margin, reaching 0.72 at k = 1 and 0.43 at k = 10. Over rounds, RF+- drops in round 1, then climbs steadily, while RF+ saturates early.}
\end{figure}

\begin{figure}[p]
    \centering
    \resultslegend\par\medskip
    \begin{subfigure}{0.49\textwidth}
        \centering
        \begin{tikzpicture}
            \begin{groupplot}[
                group style={group size=1 by 2, vertical sep=3em, x descriptions at=edge bottom},
                width=\textwidth,
                ymin=0,
                scaled y ticks=false,
                yticklabel style={/pgf/number format/fixed, /pgf/number format/precision=2},
                xtick={1,5,10,20,50}, xticklabels={1,5,10,20,50},
                xlabel={$k$},
                grid=both,
                grid style={line width=0.3pt, draw=gray!30},
            ]
            \nextgroupplot[title={P@$k$}, ylabel={Precision}]
            \addplot[color=myblue, mark=square*, solid] table[x=k, y=DINOv2_Baseline_P] {dat/iconography_k.dat};
            \addplot[color=mygreen, mark=triangle*, solid] table[x=k, y=DINOv2_RFpos_P] {dat/iconography_k.dat};
            \addplot[color=myorange, mark=diamond*, solid] table[x=k, y=DINOv2_RFposneg_P] {dat/iconography_k.dat};
            \addplot[color=myblue, mark=square, dashed] table[x=k, y=ResNet_Baseline_P] {dat/iconography_k.dat};
            \addplot[color=mygreen, mark=triangle, dashed] table[x=k, y=ResNet_RFpos_P] {dat/iconography_k.dat};
            \addplot[color=myorange, mark=diamond, dashed] table[x=k, y=ResNet_RFposneg_P] {dat/iconography_k.dat};

            \nextgroupplot[title={R@$k$}, ylabel={Recall}]
            \addplot[color=myblue, mark=square*, solid] table[x=k, y=DINOv2_Baseline_R] {dat/iconography_k.dat};
            \addplot[color=mygreen, mark=triangle*, solid] table[x=k, y=DINOv2_RFpos_R] {dat/iconography_k.dat};
            \addplot[color=myorange, mark=diamond*, solid] table[x=k, y=DINOv2_RFposneg_R] {dat/iconography_k.dat};
            \addplot[color=myblue, mark=square, dashed] table[x=k, y=ResNet_Baseline_R] {dat/iconography_k.dat};
            \addplot[color=mygreen, mark=triangle, dashed] table[x=k, y=ResNet_RFpos_R] {dat/iconography_k.dat};
            \addplot[color=myorange, mark=diamond, dashed] table[x=k, y=ResNet_RFposneg_R] {dat/iconography_k.dat};
            \end{groupplot}
        \end{tikzpicture}
        \caption{As a function of the rank cutoff $k$.}
        \label{fig:iconography_k_v}
    \end{subfigure}
    \hfill
    \begin{subfigure}{0.49\textwidth}
        \centering
        \begin{tikzpicture}
            \begin{groupplot}[
                group style={group size=1 by 2, vertical sep=3em, x descriptions at=edge bottom},
                width=\textwidth,
                ymin=0,
                scaled y ticks=false,
                yticklabel style={/pgf/number format/fixed, /pgf/number format/precision=2},
                xmin=0, xmax=10, xtick={0,1,2,3,4,5,6,7,8,9,10}, xticklabels={0,1,2,3,4,5,6,7,8,9,10},
                xlabel={Rounds},
                grid=both,
                grid style={line width=0.3pt, draw=gray!30},
            ]
            \nextgroupplot[title={P@$10$}, ylabel={Precision}]
            \addplot[color=myblue, mark=square*, mark indices={1}, solid] table[x=R, y=DINOv2_Baseline_P] {dat/iconography_rounds.dat};
            \addplot[color=mygreen, mark=triangle*, solid] table[x=R, y=DINOv2_RFpos_P] {dat/iconography_rounds.dat};
            \addplot[color=myorange, mark=diamond*, solid] table[x=R, y=DINOv2_RFposneg_P] {dat/iconography_rounds.dat};
            \addplot[color=myblue, mark=square, mark indices={1}, dashed] table[x=R, y=ResNet_Baseline_P] {dat/iconography_rounds.dat};
            \addplot[color=mygreen, mark=triangle, dashed] table[x=R, y=ResNet_RFpos_P] {dat/iconography_rounds.dat};
            \addplot[color=myorange, mark=diamond, dashed] table[x=R, y=ResNet_RFposneg_P] {dat/iconography_rounds.dat};

            \nextgroupplot[title={R@$10$}, ylabel={Recall}]
            \addplot[color=myblue, mark=square*, mark indices={1}, solid] table[x=R, y=DINOv2_Baseline_R] {dat/iconography_rounds.dat};
            \addplot[color=mygreen, mark=triangle*, solid] table[x=R, y=DINOv2_RFpos_R] {dat/iconography_rounds.dat};
            \addplot[color=myorange, mark=diamond*, solid] table[x=R, y=DINOv2_RFposneg_R] {dat/iconography_rounds.dat};
            \addplot[color=myblue, mark=square, mark indices={1}, dashed] table[x=R, y=ResNet_Baseline_R] {dat/iconography_rounds.dat};
            \addplot[color=mygreen, mark=triangle, dashed] table[x=R, y=ResNet_RFpos_R] {dat/iconography_rounds.dat};
            \addplot[color=myorange, mark=diamond, dashed] table[x=R, y=ResNet_RFposneg_R] {dat/iconography_rounds.dat};
            \end{groupplot}
        \end{tikzpicture}
        \caption{Over feedback rounds, at $k = 10$.}
        \label{fig:iconography_rounds_v}
    \end{subfigure}
    \caption{\label{fig:iconography_v}Retrieval on WikiArt (Iconography) for the DINOv2 and ResNet50 backbones, each with its baseline and relevance-feedback variants (RF+, RF+-) at $W=10$, $R=10$ rounds. Solid lines: DINOv2; dashed: ResNet50. The legend applies to all panels.}
    \Description{Same layout as the style figure, for Christian iconography. ResNet50 stays close to zero, with precision at k = 10 of 0.03 without feedback and 0.06 with RF+-. DINOv2 is much stronger: 0.21 at k = 10 without feedback and 0.54 with RF+-, and 0.80 at k = 1 with RF+-. Over rounds, DINOv2 RF+- first falls to 0.07 in round 1, then rises past the baseline from round 3 onward and keeps improving up to round 10.}
\end{figure}

On the style task (\Cref{fig:style_k_v}), the ResNet50 baseline attains the highest baseline precision (P@$k \approx 0.78$, almost flat in $k$), ahead of the DINOv2 baseline (P@$10 = 0.42$).
This is expected, as ResNet50 was fine-tuned for WikiArt style classification, so style retrieval is its training task.
Relevance feedback improves both encoders on this task: at P@$1$ it raises DINOv2 from $0.54$ to $0.95$ (RF+-) and ResNet50 from $0.78$ to $0.96$ (RF+-), the RF+- variants of the two encoders ending within a point of each other.

The more informative comparison is generalization to criteria not seen during fine-tuning.
On the artist (\Cref{fig:artist_k_v}) and iconography (\Cref{fig:iconography_k_v}) tasks, the ResNet50 baseline drops sharply (P@$1 = 0.13$ and $0.05$), while the DINOv2 baseline is markedly stronger (P@$1 = 0.34$ and $0.36$).
Relevance feedback improves ResNet50 on these tasks as well, but the gain is limited: for $k \geq 5$, even with full positive-and-negative feedback, ResNet50 does not reach the DINOv2 baseline without any feedback (P@$10 = 0.12$ vs.\ $0.16$ on artist, and $0.06$ vs.\ $0.21$ on iconography).
This is consistent with how the feedback operates: it re-ranks candidates within the neighborhood defined by the encoder, and cannot retrieve relevant images that the encoder embeds far from the query.
When the underlying features are poorly aligned with the criterion, as for ResNet50 off its training task, the achievable improvement is bounded.
The choice of encoder therefore matters more than the feedback for these criteria.

Applied to DINOv2, relevance feedback yields larger gains, and the positive-plus-negative variant (RF+-) is consistently the best configuration.
A few rounds of feedback thus let the general-purpose encoder overtake the fine-tuned ResNet50 baseline on its own training task among the top-ranked results ($k \leq 10$, e.g.\ P@$10 = 0.85$ vs.\ $0.79$), although ResNet50 with feedback remains ahead on this task (P@$10 = 0.95$).
On artist and iconography, the general-purpose encoder with feedback clearly outperforms every ResNet50 configuration.

The plots by feedback round (\Cref{fig:style_rounds_v,fig:artist_rounds_v,fig:iconography_rounds_v}) start at round 0 from the baseline, that is the ranking from the query alone, and show a characteristic behavior of RF+-.
After the first round of feedback, its precision drops \emph{below} the corresponding baseline for both encoders (e.g.\ P@$10 = 0.07$ vs.\ $0.21$ for DINOv2 on iconography): with only a handful of positives collected, the negative term in the score dominates and over-penalizes candidates, distorting the ranking, as observed in the session of \Cref{fig:session2}.
As further rounds accumulate positive examples, the two terms balance and RF+- climbs back, overtaking the baseline at round 2 or 3 and RF+ at round 3 (round 5 for ResNet50 on artist), and continues to improve up to round 10.
RF+, in contrast, improves monotonically but saturates quickly at a lower plateau.
Negative feedback thus provides the largest gains, but only once enough positive evidence has accumulated to stabilize the score, so several rounds are needed to realize its benefit.

\section{Conclusion}%
\label{sec:conclu}

In this paper, we introduced a human-centric content-based image retrieval framework for the visual arts.
It combines a self-supervised DINOv2 encoder, which produces general-purpose embeddings without task-specific fine-tuning, with an interactive loop that lets the user refine a search through positive and negative feedback.
We evaluated the framework by mimicking user behavior, performing image retrieval on the WikiArt dataset under three distinct and complementary criteria, namely style, artist, and Christian iconography.

Our experiments show that the DINOv2 encoder supports retrieval across all three criteria, whereas the fine-tuned ResNet50 baseline performs well only on its training task, style retrieval, and degrades sharply on artist and iconography retrieval.
Relevance feedback improves every configuration, with the positive-and-negative variant performing best and the largest gains on the more abstract criteria.
Its effect is nonetheless bounded by the encoder: applied to ResNet50 on artist and iconography, feedback is not sufficient to reach the feedback-free DINOv2 baseline, since re-ranking cannot compensate for features poorly aligned with the criterion.
Combining a general-purpose encoder with relevance feedback is thus what lets the framework match the task-specialized baseline on its training task and outperform it on criteria it was not trained for.

Several directions remain open for future work.
A natural extension is to move beyond purely visual similarity by incorporating textual information, such as titles, descriptions, or other metadata.
Also, integrating the encoder and the feedback mechanism into a deployed interactive tool would make the approach directly usable by art historians and the broader public.

\begin{acks}
The authors thank Giovanna Castellano and Gennaro Vessio for making their code publicly available.
This research was partially supported by the Belgian Federal Science Policy (BELSPO) through the FED-tWIN project Prf-2022-050 BALaTAI, and by the Flanders AI Research Program under grant number 174P07826.
\end{acks}

\clearpage
\bibliography{bib}


\begin{thebibliography}{28}


\ifx \showCODEN    \undefined \def \showCODEN     #1{\unskip}     \fi
\ifx \showISBNx    \undefined \def \showISBNx     #1{\unskip}     \fi
\ifx \showISBNxiii \undefined \def \showISBNxiii  #1{\unskip}     \fi
\ifx \showISSN     \undefined \def \showISSN      #1{\unskip}     \fi
\ifx \showLCCN     \undefined \def \showLCCN      #1{\unskip}     \fi
\ifx \shownote     \undefined \def \shownote      #1{#1}          \fi
\ifx \showarticletitle \undefined \def \showarticletitle #1{#1}   \fi
\ifx \showURL      \undefined \def \showURL       {\relax}        \fi
\providecommand\bibfield[2]{#2}
\providecommand\bibinfo[2]{#2}
\providecommand\natexlab[1]{#1}
\providecommand\showeprint[2][]{arXiv:#2}
\makeatletter
\@ifundefined{NAT@parse@date}{}{\let\NAT@parse@date@orig\NAT@parse@date}
\@ifundefined{NAT@parse@date}{}{\def\NAT@parse@date#1#2#3#4#5#6@@{\NAT@parse@date@orig#1#2#3#4#5#6@@\def\NAT@tempyear{0000}\def\NAT@tempexlab{{?}}\ifx\NAT@year\NAT@tempyear\ifx\NAT@exlab\NAT@tempexlab\def\NAT@date{[n.\,d.]}\else\edef\NAT@date{[n.\,d.]\NAT@exlab}\fi\fi}}
\makeatother

\bibitem[Babenko et~al\mbox{.}(2014)]%
        {babenkoNeural2014}
\bibfield{author}{\bibinfo{person}{Artem Babenko}, \bibinfo{person}{Anton
  Slesarev}, \bibinfo{person}{Alexandr Chigorin}, {and} \bibinfo{person}{Victor
  Lempitsky}.} \bibinfo{year}{2014}\natexlab{}.
\newblock \showarticletitle{Neural {{Codes}} for {{Image Retrieval}}}. In
  \bibinfo{booktitle}{\emph{Computer {{Vision}} -- {{ECCV}} 2014}},
  \bibfield{editor}{\bibinfo{person}{David Fleet}, \bibinfo{person}{Tomas
  Pajdla}, \bibinfo{person}{Bernt Schiele}, {and} \bibinfo{person}{Tinne
  Tuytelaars}} (Eds.). \bibinfo{publisher}{Springer International Publishing},
  \bibinfo{address}{Cham}, \bibinfo{pages}{584--599}.
\newblock
\showISBNx{978-3-319-10590-1}


\bibitem[Baldrati et~al\mbox{.}(2022)]%
        {baldratiExploiting2022}
\bibfield{author}{\bibinfo{person}{Alberto Baldrati}, \bibinfo{person}{Marco
  Bertini}, \bibinfo{person}{Tiberio Uricchio}, {and} \bibinfo{person}{Alberto
  Del~Bimbo}.} \bibinfo{year}{2022}\natexlab{}.
\newblock \showarticletitle{Exploiting {{CLIP-Based Multi-modal Approach}} for
  {{Artwork Classification}} and {{Retrieval}}}. In
  \bibinfo{booktitle}{\emph{The {{Future}} of {{Heritage Science}} and
  {{Technologies}}: {{ICT}} and {{Digital Heritage}}}},
  \bibfield{editor}{\bibinfo{person}{Rocco Furferi}, \bibinfo{person}{Lapo
  Governi}, \bibinfo{person}{Yary Volpe}, \bibinfo{person}{Kate Seymour},
  \bibinfo{person}{Anna Pelagotti}, {and} \bibinfo{person}{Francesco
  Gherardini}} (Eds.). \bibinfo{publisher}{Springer International Publishing},
  \bibinfo{pages}{140--149}.
\newblock


\bibitem[Baldrati et~al\mbox{.}(2023)]%
        {baldratiComposed2023}
\bibfield{author}{\bibinfo{person}{Alberto Baldrati}, \bibinfo{person}{Marco
  Bertini}, \bibinfo{person}{Tiberio Uricchio}, {and} \bibinfo{person}{Alberto
  Del~Bimbo}.} \bibinfo{year}{2023}\natexlab{}.
\newblock \showarticletitle{Composed {{Image Retrieval}} Using {{Contrastive
  Learning}} and {{Task-oriented CLIP-based Features}}}.
\newblock \bibinfo{journal}{\emph{ACM Trans. Multimedia Comput. Commun. Appl.}}
  \bibinfo{volume}{20}, \bibinfo{number}{3} (\bibinfo{year}{2023}),
  \bibinfo{pages}{62:1--62:24}.
\newblock


\bibitem[Bay et~al\mbox{.}(2006)]%
        {bay_surf_2006}
\bibfield{author}{\bibinfo{person}{Herbert Bay}, \bibinfo{person}{Tinne
  Tuytelaars}, {and} \bibinfo{person}{Luc Van~Gool}.}
  \bibinfo{year}{2006}\natexlab{}.
\newblock \showarticletitle{{SURF}: Speeded Up Robust Features}. In
  \bibinfo{booktitle}{\emph{Computer Vision – {ECCV} 2006}},
  \bibfield{editor}{\bibinfo{person}{Aleš Leonardis}, \bibinfo{person}{Horst
  Bischof}, {and} \bibinfo{person}{Axel Pinz}} (Eds.).
  \bibinfo{publisher}{Springer Berlin Heidelberg}, \bibinfo{address}{Berlin,
  Heidelberg}, \bibinfo{pages}{404--417}.
\newblock
\showISBNx{978-3-540-33833-8}


\bibitem[Castellano et~al\mbox{.}(2021a)]%
        {castellanoRetrieving2021}
\bibfield{author}{\bibinfo{person}{Giovanna Castellano},
  \bibinfo{person}{Eufemia Lella}, {and} \bibinfo{person}{Gennaro Vessio}.}
  \bibinfo{year}{2021}\natexlab{a}.
\newblock \showarticletitle{Retrieving {{Visually Linked Digitized
  Paintings}}}.
\newblock In \bibinfo{booktitle}{\emph{Data {{Analytics}} for {{Cultural
  Heritage}}: {{Current Trends}} and {{Concepts}}}},
  \bibfield{editor}{\bibinfo{person}{Abdelhak Belhi},
  \bibinfo{person}{Abdelaziz Bouras}, \bibinfo{person}{Abdulaziz~Khalid
  Al-Ali}, {and} \bibinfo{person}{Abdul~Hamid Sadka}} (Eds.).
  \bibinfo{publisher}{Springer International Publishing},
  \bibinfo{address}{Cham}, \bibinfo{pages}{233--247}.
\newblock
\showISBNx{978-3-030-66777-1}


\bibitem[Castellano et~al\mbox{.}(2021b)]%
        {castellanoVisual2021}
\bibfield{author}{\bibinfo{person}{Giovanna Castellano},
  \bibinfo{person}{Eufemia Lella}, {and} \bibinfo{person}{Gennaro Vessio}.}
  \bibinfo{year}{2021}\natexlab{b}.
\newblock \showarticletitle{Visual Link Retrieval and Knowledge Discovery in
  Painting Datasets}.
\newblock \bibinfo{journal}{\emph{Multimedia Tools and Applications}}
  \bibinfo{volume}{80}, \bibinfo{number}{5} (\bibinfo{year}{2021}),
  \bibinfo{pages}{6599--6616}.
\newblock


\bibitem[Castellano and Vessio(2021a)]%
        {castellanoBrief2021}
\bibfield{author}{\bibinfo{person}{Giovanna Castellano} {and}
  \bibinfo{person}{Gennaro Vessio}.} \bibinfo{year}{2021}\natexlab{a}.
\newblock \showarticletitle{A {{Brief Overview}} of {{Deep Learning
  Approaches}} to {{Pattern Extraction}} and {{Recognition}} in {{Paintings}}
  and {{Drawings}}}. In \bibinfo{booktitle}{\emph{Pattern {{Recognition}}.
  {{ICPR International Workshops}} and {{Challenges}}}}
  \emph{(\bibinfo{series}{Lecture {{Notes}} in {{Computer Science}}})}.
  \bibinfo{publisher}{Springer International Publishing},
  \bibinfo{address}{Cham}, \bibinfo{pages}{487--501}.
\newblock


\bibitem[Castellano and Vessio(2021b)]%
        {castellanoDeep2021}
\bibfield{author}{\bibinfo{person}{Giovanna Castellano} {and}
  \bibinfo{person}{Gennaro Vessio}.} \bibinfo{year}{2021}\natexlab{b}.
\newblock \showarticletitle{Deep Learning Approaches to Pattern Extraction and
  Recognition in Paintings and Drawings: An Overview}.
\newblock \bibinfo{journal}{\emph{Neural Computing and Applications}}
  \bibinfo{volume}{33}, \bibinfo{number}{19} (\bibinfo{year}{2021}),
  \bibinfo{pages}{12263--12282}.
\newblock


\bibitem[Castellano and Vessio(2022)]%
        {castellanoDeep2022}
\bibfield{author}{\bibinfo{person}{Giovanna Castellano} {and}
  \bibinfo{person}{Gennaro Vessio}.} \bibinfo{year}{2022}\natexlab{}.
\newblock \showarticletitle{A {{Deep Learning Approach}} to {{Clustering Visual
  Arts}}}.
\newblock \bibinfo{journal}{\emph{International Journal of Computer Vision}}
  \bibinfo{volume}{130}, \bibinfo{number}{11} (\bibinfo{year}{2022}),
  \bibinfo{pages}{2590--2605}.
\newblock


\bibitem[{Companioni-Brito} et~al\mbox{.}(2018)]%
        {companioni-britoMobileBased2018}
\bibfield{author}{\bibinfo{person}{Claudia {Companioni-Brito}},
  \bibinfo{person}{Zygred {Mariano-Calibjo}}, \bibinfo{person}{Mohamed
  Elawady}, {and} \bibinfo{person}{Sule Yildirim}.}
  \bibinfo{year}{2018}\natexlab{}.
\newblock \showarticletitle{Mobile-{{Based Painting Photo Retrieval Using
  Combined Features}}}. In \bibinfo{booktitle}{\emph{Image {{Analysis}} and
  {{Recognition}}}}. \bibinfo{publisher}{Springer International Publishing},
  \bibinfo{pages}{278--284}.
\newblock


\bibitem[Deng et~al\mbox{.}(2009)]%
        {dengImageNet2009}
\bibfield{author}{\bibinfo{person}{Jia Deng}, \bibinfo{person}{Wei Dong},
  \bibinfo{person}{Richard Socher}, \bibinfo{person}{Li-Jia Li},
  \bibinfo{person}{Kai Li}, {and} \bibinfo{person}{Li {Fei-Fei}}.}
  \bibinfo{year}{2009}\natexlab{}.
\newblock \showarticletitle{{{ImageNet}}: {{A}} Large-Scale Hierarchical Image
  Database}. In \bibinfo{booktitle}{\emph{2009 {{IEEE Conference}} on
  {{Computer Vision}} and {{Pattern Recognition}}}}. \bibinfo{pages}{248--255}.
\newblock


\bibitem[Dubey(2021)]%
        {dubey2021decade}
\bibfield{author}{\bibinfo{person}{Shiv~Ram Dubey}.}
  \bibinfo{year}{2021}\natexlab{}.
\newblock \showarticletitle{A Decade Survey of Content Based Image Retrieval
  Using Deep Learning}.
\newblock \bibinfo{journal}{\emph{IEEE Transactions on Circuits and Systems for
  Video Technology}} \bibinfo{volume}{32}, \bibinfo{number}{5}
  (\bibinfo{year}{2021}), \bibinfo{pages}{2687--2704}.
\newblock


\bibitem[Efthymiou et~al\mbox{.}(2021)]%
        {efthymiouGraph2021}
\bibfield{author}{\bibinfo{person}{Athanasios Efthymiou},
  \bibinfo{person}{Stevan Rudinac}, \bibinfo{person}{Monika Kackovic},
  \bibinfo{person}{Marcel Worring}, {and} \bibinfo{person}{Nachoem~M.
  Wijnberg}.} \bibinfo{year}{2021}\natexlab{}.
\newblock \showarticletitle{Graph {{Neural Networks}} for {{Knowledge Enhanced
  Visual Representation}} of {{Paintings}}}. In
  \bibinfo{booktitle}{\emph{Proceedings of the 29th {{ACM International
  Conference}} on {{Multimedia}}}}. \bibinfo{publisher}{ACM},
  \bibinfo{pages}{3710--3719}.
\newblock


\bibitem[Garcia et~al\mbox{.}(2019)]%
        {garciaContextAware2019}
\bibfield{author}{\bibinfo{person}{Noa Garcia}, \bibinfo{person}{Benjamin
  Renoust}, {and} \bibinfo{person}{Yuta Nakashima}.}
  \bibinfo{year}{2019}\natexlab{}.
\newblock \showarticletitle{Context-{{Aware Embeddings}} for {{Automatic Art
  Analysis}}}. In \bibinfo{booktitle}{\emph{Proceedings of the 2019
  {{International Conference}} on {{Multimedia Retrieval}}}}.
  \bibinfo{publisher}{ACM}, \bibinfo{pages}{25--33}.
\newblock


\bibitem[Guo et~al\mbox{.}(2018)]%
        {guoDialogbased2018}
\bibfield{author}{\bibinfo{person}{Xiaoxiao Guo}, \bibinfo{person}{Hui Wu},
  \bibinfo{person}{Yu Cheng}, \bibinfo{person}{Steven Rennie},
  \bibinfo{person}{Gerald Tesauro}, {and} \bibinfo{person}{Rogerio Feris}.}
  \bibinfo{year}{2018}\natexlab{}.
\newblock \showarticletitle{Dialog-Based {{Interactive Image Retrieval}}}. In
  \bibinfo{booktitle}{\emph{Advances in {{Neural Information Processing
  Systems}}}}, Vol.~\bibinfo{volume}{31}. \bibinfo{publisher}{Curran
  Associates, Inc.}
\newblock


\bibitem[He et~al\mbox{.}(2016)]%
        {heDeep2016}
\bibfield{author}{\bibinfo{person}{Kaiming He}, \bibinfo{person}{Xiangyu
  Zhang}, \bibinfo{person}{Shaoqing Ren}, {and} \bibinfo{person}{Jian Sun}.}
  \bibinfo{year}{2016}\natexlab{}.
\newblock \showarticletitle{Deep Residual Learning for Image Recognition}. In
  \bibinfo{booktitle}{\emph{Proceedings of the {IEEE} Conference on Computer
  Vision and Pattern Recognition (CVPR)}}. \bibinfo{pages}{770--778}.
\newblock


\bibitem[Kelek et~al\mbox{.}(2019)]%
        {kelekPainter2019}
\bibfield{author}{\bibinfo{person}{Mehmet~Oguz Kelek},
  \bibinfo{person}{Nurullah Calik}, {and} \bibinfo{person}{Tulay Yildirim}.}
  \bibinfo{year}{2019}\natexlab{}.
\newblock \showarticletitle{Painter {{Classification Over}} the {{Novel Art
  Painting Data Set}} via {{The Latest Deep Neural Networks}}}.
\newblock \bibinfo{journal}{\emph{Procedia Computer Science}}
  \bibinfo{volume}{154} (\bibinfo{year}{2019}), \bibinfo{pages}{369--376}.
\newblock


\bibitem[Lowe(1999)]%
        {lowe_object_1999}
\bibfield{author}{\bibinfo{person}{D.G. Lowe}.}
  \bibinfo{year}{1999}\natexlab{}.
\newblock \showarticletitle{Object recognition from local scale-invariant
  features}. In \bibinfo{booktitle}{\emph{Proceedings of the Seventh {IEEE}
  International Conference on Computer Vision}}, Vol.~\bibinfo{volume}{2}.
  \bibinfo{pages}{1150--1157 vol.2}.
\newblock


\bibitem[Masclef et~al\mbox{.}(2023)]%
        {masclefDeep2024}
\bibfield{author}{\bibinfo{person}{Tess Masclef}, \bibinfo{person}{Mihaela
  Scuturici}, \bibinfo{person}{Benjamin Bertin}, \bibinfo{person}{Vincent
  Barrellon}, \bibinfo{person}{Vasile-Marian Scuturici}, {and}
  \bibinfo{person}{Serge Miguet}.} \bibinfo{year}{2023}\natexlab{}.
\newblock \showarticletitle{A {{Deep Learning Approach}} for~{{Painting
  Retrieval Based}} on~{{Genre Similarity}}}. In
  \bibinfo{booktitle}{\emph{International Conference on Image {{Analysis}} and
  {{Processing}}}}. \bibinfo{pages}{270--281}.
\newblock
\showISBNx{978-3-031-51026-7}


\bibitem[Oquab et~al\mbox{.}(2024)]%
        {oquab2023dinov2}
\bibfield{author}{\bibinfo{person}{Maxime Oquab}, \bibinfo{person}{Timothée
  Darcet}, \bibinfo{person}{Theo Moutakanni}, \bibinfo{person}{Huy~V. Vo},
  \bibinfo{person}{Marc Szafraniec}, \bibinfo{person}{Vasil Khalidov},
  \bibinfo{person}{Pierre Fernandez}, \bibinfo{person}{Daniel Haziza},
  \bibinfo{person}{Francisco Massa}, \bibinfo{person}{Alaaeldin El-Nouby},
  \bibinfo{person}{Russell Howes}, \bibinfo{person}{Po-Yao Huang},
  \bibinfo{person}{Hu Xu}, \bibinfo{person}{Vasu Sharma},
  \bibinfo{person}{Shang-Wen Li}, \bibinfo{person}{Wojciech Galuba},
  \bibinfo{person}{Mike Rabbat}, \bibinfo{person}{Mido Assran},
  \bibinfo{person}{Nicolas Ballas}, \bibinfo{person}{Gabriel Synnaeve},
  \bibinfo{person}{Ishan Misra}, \bibinfo{person}{Herve Jegou},
  \bibinfo{person}{Julien Mairal}, \bibinfo{person}{Patrick Labatut},
  \bibinfo{person}{Armand Joulin}, {and} \bibinfo{person}{Piotr Bojanowski}.}
  \bibinfo{year}{2024}\natexlab{}.
\newblock \showarticletitle{DINOv2: Learning Robust Visual Features without
  Supervision}.
\newblock \bibinfo{journal}{\emph{Transactions on Machine Learning Research}}
  (\bibinfo{year}{2024}).
\newblock


\bibitem[Rocchio(1971)]%
        {rocchio1971relevance}
\bibfield{author}{\bibinfo{person}{J.~J. Rocchio}.}
  \bibinfo{year}{1971}\natexlab{}.
\newblock \showarticletitle{Relevance Feedback in Information Retrieval}.
\newblock In \bibinfo{booktitle}{\emph{The {SMART} Retrieval System:
  Experiments in Automatic Document Processing}},
  \bibfield{editor}{\bibinfo{person}{Gerard Salton}} (Ed.).
  \bibinfo{publisher}{Prentice-Hall}, \bibinfo{address}{Englewood Cliffs, NJ},
  \bibinfo{pages}{313--323}.
\newblock


\bibitem[Saleh and Elgammal(2015)]%
        {saleh2015wikiart}
\bibfield{author}{\bibinfo{person}{Babak Saleh} {and} \bibinfo{person}{Ahmed
  Elgammal}.} \bibinfo{year}{2015}\natexlab{}.
\newblock \showarticletitle{Large-Scale Classification of Fine-Art Paintings:
  Learning the Right Metric on the Right Feature}.
\newblock \bibinfo{journal}{\emph{arXiv preprint arXiv:1505.00855}}
  (\bibinfo{year}{2015}).
\newblock
\newblock
\shownote{Source of the WikiArt dataset; collection available at
  \url{https://www.wikiart.org}}.


\bibitem[Tyagi et~al\mbox{.}(2026)]%
        {tyagi2026enhanced}
\bibfield{author}{\bibinfo{person}{Surbhi Tyagi}, \bibinfo{person}{Praveen
  Shukla}, \bibinfo{person}{Partap Singh}, {and} \bibinfo{person}{Hitesh
  Tekchandani}.} \bibinfo{year}{2026}\natexlab{}.
\newblock \showarticletitle{Enhanced content-based image retrieval via hybrid
  color, texture, and deep learning features}.
\newblock \bibinfo{journal}{\emph{Scientific Reports}} (\bibinfo{year}{2026}).
\newblock


\bibitem[Yemelianenko et~al\mbox{.}(2023)]%
        {yemelianenkoLearning2023}
\bibfield{author}{\bibinfo{person}{Tetiana Yemelianenko},
  \bibinfo{person}{Iuliia Tkachenko}, \bibinfo{person}{Tess Masclef},
  \bibinfo{person}{Mihaela Scuturici}, {and} \bibinfo{person}{Serge Miguet}.}
  \bibinfo{year}{2023}\natexlab{}.
\newblock \showarticletitle{Learning to Rank Approach for Refining Image
  Retrieval in Visual Arts}. In \bibinfo{booktitle}{\emph{Proceedings - 2023
  {{IEEE}}/{{CVF International Conference}} on {{Computer Vision Workshops}},
  {{ICCVW}} 2023}}.
\newblock


\bibitem[Yilma and Leiva(2023)]%
        {yilmaElements2023}
\bibfield{author}{\bibinfo{person}{Bereket~A. Yilma} {and}
  \bibinfo{person}{Luis~A. Leiva}.} \bibinfo{year}{2023}\natexlab{}.
\newblock \showarticletitle{The {{Elements}} of {{Visual Art Recommendation}}:
  {{Learning Latent Semantic Representations}} of {{Paintings}}}. In
  \bibinfo{booktitle}{\emph{Conference on {{Human Factors}} in {{Computing
  Systems}} - {{Proceedings}}}}.
\newblock


\bibitem[Yue et~al\mbox{.}(2011)]%
        {yueContentbased2011}
\bibfield{author}{\bibinfo{person}{Jun Yue}, \bibinfo{person}{Zhenbo Li},
  \bibinfo{person}{Lu Liu}, {and} \bibinfo{person}{Zetian Fu}.}
  \bibinfo{year}{2011}\natexlab{}.
\newblock \showarticletitle{Content-Based Image Retrieval Using Color and
  Texture Fused Features}.
\newblock \bibinfo{journal}{\emph{Mathematical and Computer Modelling}}
  \bibinfo{volume}{54}, \bibinfo{number}{3} (\bibinfo{year}{2011}),
  \bibinfo{pages}{1121--1127}.
\newblock


\bibitem[Zhao et~al\mbox{.}(2016)]%
        {zhaoContent2016}
\bibfield{author}{\bibinfo{person}{Zhijie Zhao}, \bibinfo{person}{Qin Tian},
  \bibinfo{person}{Huadong Sun}, \bibinfo{person}{Xuesong Jin}, {and}
  \bibinfo{person}{Junxi Guo}.} \bibinfo{year}{2016}\natexlab{}.
\newblock \showarticletitle{{Content Based Image Retrieval Scheme using Color,
  Texture and Shape Features}}.
\newblock \bibinfo{journal}{\emph{International Journal of Signal Processing,
  Image Processing and Pattern Recognition}} \bibinfo{volume}{9},
  \bibinfo{number}{1} (\bibinfo{year}{2016}), \bibinfo{pages}{203--212}.
\newblock


\bibitem[Zhou and Huang(2003)]%
        {zhou2003relevance}
\bibfield{author}{\bibinfo{person}{Xiang~Sean Zhou} {and}
  \bibinfo{person}{Thomas~S Huang}.} \bibinfo{year}{2003}\natexlab{}.
\newblock \showarticletitle{Relevance feedback in image retrieval: A
  comprehensive review}.
\newblock \bibinfo{journal}{\emph{Multimedia systems}} \bibinfo{volume}{8},
  \bibinfo{number}{6} (\bibinfo{year}{2003}), \bibinfo{pages}{536--544}.
\newblock


\end{thebibliography}
\clearpage

\appendix
\section{The fine-tuned ResNet50 baseline}%
\label{app:resnet50}

We reproduced the code of Masclef et al.~\cite{masclefDeep2024} from the description given in the article, fine-tuning an ImageNet-pretrained ResNet50 for style classification on WikiArt.
Style is also one of our evaluation criteria.
This appendix documents our implementation so that the baseline is fully reproducible; the source code is also available in our repository.
On top of the resulting embeddings, we apply the same cosine-similarity ranking and relevance-feedback procedure as for DINOv2, so that the comparison isolates the effect of the feature extractor.

\paragraph{Architecture.}
The encoder is a ResNet50 initialized with ImageNet weights, whose final classification layer is replaced by an identity, exposing the $2048$-dimensional global average-pooled features.
On top we add an \emph{embedding head}, a linear layer $2048 \to 512$ followed by a ReLU, and a \emph{classification head}, a linear layer $512 \to C$ where $C$ is the number of classes, used only during training.
The whole network is fine-tuned; the backbone is not frozen.
At retrieval time the classification head is discarded and the $512$-dimensional post-ReLU activation is used as the image embedding.

\paragraph{Training data.}
Fine-tuning is a style-classification task on WikiArt, using the $27$ style labels as ground truth.
To limit the imbalance between styles, we sample at most $2{,}500$ images per class without replacement; classes with fewer images contribute all of them.
From this balanced set, an $80/20$ split provides a held-out subset used only to monitor validation accuracy during training; it is not the retrieval evaluation set.
Sampling and splitting use fixed random seeds for reproducibility.

\paragraph{Preprocessing.}
Images are resized to $224 \times 224$ and normalized with the standard ImageNet per-channel mean and standard deviation.
During training we apply a random rotation of $\pm 10^\circ$ as the only data augmentation; no augmentation is used at inference.

\paragraph{Optimization.}
The network is trained by minimizing the cross-entropy on the style logits with the Adam optimizer, a learning rate of $10^{-5}$, and a batch size of $32$, for $50$ epochs.
\Cref{tab:resnet50-hparams} summarizes the hyperparameters; they follow the configuration reported by Masclef et al.~\cite{masclefDeep2024}.

\paragraph{Embedding extraction.}
Once trained, each image of the collection is passed through the network in evaluation mode, yielding one $512$-dimensional embedding.
Retrieval then ranks candidates by cosine similarity to the query embedding, exactly as for the DINOv2 system, ensuring a comparison that differs only in the feature extractor.

\begin{table}[ht]
  \centering
  \caption{Hyperparameters used to fine-tune the ResNet50 baseline.}
  \label{tab:resnet50-hparams}
  \begin{tabular}{ll}
    \hline
    Hyperparameter & Value \\
    \hline
    Backbone initialization & ImageNet (\texttt{IMAGENET1K\_V1}) \\
    Embedding dimension & $512$ \\
    Optimizer & Adam \\
    Learning rate & $10^{-5}$ \\
    Loss & Cross-entropy \\
    Epochs & $50$ \\
    Batch size & $32$ \\
    Samples per class & $\leq 2{,}500$ \\
    Train/validation split & $80/20$ \\
    Data augmentation & Random rotation $\pm 10^\circ$ \\
    Trainable parameters & Entire network \\
    \hline
  \end{tabular}
\end{table}

\section{Construction of the artist and iconography labels}%
\label{app:labels}

We evaluate retrieval under three ground-truth taxonomies on WikiArt, all derived from the image filenames without any manual annotation or neural inference.
WikiArt filenames follow the convention \texttt{<artist>\_<title>[\_<year>]}, with artist and title as hyphenated lowercase slugs, and images are stored in subfolders named after their artistic style.
The \emph{style} taxonomy uses the subfolder name directly, giving the $27$ WikiArt styles.
The \emph{artist} and \emph{iconography} taxonomies are constructed as described below.

\paragraph{Artist.}
We take the filename prefix before the first underscore as the artist slug, and normalize it to a readable name by replacing hyphens with spaces and title-casing it (e.g.\ \texttt{aaron-siskind} $\to$ \emph{Aaron Siskind}).
To keep the evaluation statistically meaningful, we retain only artists with at least $10$ paintings, discarding the long tail.
This yields $976$ artists over $79{,}486$ labeled images.
The artist name is taken as-is from the filename and is not checked against an authority file, so any attribution error in WikiArt propagates to the labels.

\paragraph{Iconography.}
This taxonomy groups paintings by the Christian scene they depict, inferred from the painting title (the filename part after the first underscore).
We choose to focus on Christian iconography for three reasons.
First, Christian scenes form a codified repertoire: each scene follows established conventions of composition, figures, and attributes, so that it is a well-defined, visually grounded criterion.
Second, these scenes are depicted across several centuries, regions, and styles, so that this criterion is partly independent of style and artist, and tests whether retrieval generalizes beyond them.
Third, Christian subjects are among the most frequent in the Western painting that dominates WikiArt, and they are usually titled with standard names (e.g.\ \emph{Annunciation}, \emph{Lamentation}), which makes them identifiable from titles alone.
Each normalized title is classified by an ordered list of keyword rules, where each rule maps a scene category to a set of substrings, and the first matching rule wins; we show the complete set of rules in \Cref{tab:iconography-rules}.
Titles matching no rule are excluded, as they are not recognized as depicting one of the target scenes.
The rules are deliberately kept strict to favor precision: keywords that conflate iconographically distinct scenes (for example \emph{Supper at Emmaus}, a post-Resurrection appearance rather than the Last Supper, or the over-broad Marian catch-alls \texttt{virgin of} and \texttt{our lady of}) are excluded.
This procedure yields $1{,}491$ labeled images across $11$ categories, with the per-category counts reported in \Cref{tab:iconography-counts}.
Because the labels are title-based, this is a high-precision but low-recall labeling: a painting whose title does not name the scene is missed, and in rare cases a keyword may mislabel a title.

For the artist and iconography taxonomies, only the labeled images are used as queries, while the entire $81{,}444$-image collection forms the search pool, so unlabeled images act as distractors that are never counted as relevant.

\begin{table}[ht]
  \centering
  \caption{Per-category image counts for the Christian iconography taxonomy.}
  \label{tab:iconography-counts}
  \begin{tabular}{lr}
    \hline
    Iconographic category & Images \\
    \hline
    Madonna and Child & $374$ \\
    Nativity / Adoration & $229$ \\
    Passion / Crucifixion & $220$ \\
    Holy Family / Flight into Egypt & $171$ \\
    Annunciation & $167$ \\
    Piet\`a / Lamentation & $141$ \\
    Assumption / Coronation of the Virgin & $68$ \\
    Last Supper & $47$ \\
    Baptism of Christ & $34$ \\
    Resurrection / Ascension & $23$ \\
    Transfiguration & $17$ \\
    \hline
    Total & $1{,}491$ \\
    \hline
  \end{tabular}
\end{table}

\begin{table}[h]
  \centering
  \caption{Ordered keyword rules used to assign Christian-iconography labels to
    WikiArt paintings from their titles. Rules are evaluated top to bottom and the
    first match wins; a title matches a rule if any of its substrings occurs in the
    normalized title. Titles matching no rule are excluded.}
  \label{tab:iconography-rules}
  \begin{tabular}{rL{0.18\linewidth}L{0.64\linewidth}}
    \hline
    \# & Category & Keyword substrings \\
    \hline
    1  & Piet\`a / Lamentation
       & \texttt{pieta}, \texttt{piet\`a}, \texttt{lamentation}, \texttt{deposition from}, \texttt{entombment of}, \texttt{descent from the cross} \\
    2  & Last Supper
       & \texttt{last supper} \\
    3  & Transfiguration
       & \texttt{transfiguration} \\
    4  & Annunciation
       & \texttt{annunciation} \\
    5  & Baptism of Christ
       & \texttt{baptism of christ}, \texttt{baptism of jesus} \\
    6  & Nativity / Adoration
       & \texttt{nativity}, \texttt{adoration of the magi}, \texttt{adoration of the shepherds}, \texttt{adoration of the kings}, \texttt{epiphany}, \texttt{birth of christ}, \texttt{birth of jesus} \\
    7  & Assumption / Coronation of the Virgin
       & \texttt{assumption of the virgin}, \texttt{assumption of mary}, \texttt{coronation of the virgin} \\
    8  & Resurrection / Ascension
       & \texttt{resurrection of christ}, \texttt{resurrection of jesus}, \texttt{ascension of christ}, \texttt{ascension of jesus} \\
    9  & Passion / Crucifixion
       & \texttt{crucifixion}, \texttt{calvary}, \texttt{golgotha}, \texttt{via dolorosa}, \texttt{carrying the cross}, \texttt{christ on the cross}, \texttt{jesus on the cross} \\
    10 & Madonna and Child
       & \texttt{madonna and child}, \texttt{virgin and child}, \texttt{madonna with child}, \texttt{virgin with child}, \texttt{madonna col bambino} \\
    11 & Holy Family / Flight into Egypt
       & \texttt{holy family}, \texttt{flight into egypt}, \texttt{rest on the flight}, \texttt{rest during the flight} \\
    \hline
  \end{tabular}
\end{table}

\end{document}